\pdfoutput=1
\PassOptionsToPackage{dvipsnames,table}{xcolor}
\PassOptionsToPackage{capitalize}{cleveref}
\PassOptionsToPackage{hyphens}{url}
\documentclass{fairmeta}

\usepackage{amsmath,amssymb}
\usepackage[shortlabels,inline]{enumitem}

\usepackage{cuted} %

\usepackage{currfile} %

\usepackage{caption} %

\PassOptionsToPackage{nameinlink}{cleveref}%
\usepackage{multirow}
\usepackage{makecell}
\usepackage{colortbl}
\usepackage{pifont}
\usepackage{xspace}
\usepackage{bm}
\usepackage{adjustbox}
\usepackage{threeparttable}
\usepackage{tabularx}
\usepackage{wrapfig}
\usepackage{microtype}
\usepackage{tikz}
\usetikzlibrary{positioning,arrows.meta,fit,backgrounds,calc,shapes.geometric,decorations.pathreplacing,shadows}
\usepackage{pgfplots}
\pgfplotsset{compat=1.17}

\newcommand{\z}{\mathbf{z}}
\newcommand{\zhat}{\hat{\mathbf{z}}}
\newcommand{\obs}{\mathbf{o}}
\newcommand{\act}{\mathbf{a}}
\newcommand{\st}{\mathbf{s}}
\newcommand{\enc}{E_\phi}
\newcommand{\dec}{D_\theta}
\newcommand{\pol}{\pi_\psi}
\providecommand{\cmark}{\ding{51}}
\providecommand{\xmark}{\ding{55}}
\providecommand{\eg}{e.g.\xspace}

\renewcommand{\paragraph}[1]{\par\vspace{.5em}\noindent\textbf{#1}}

\IfFileExists{numbers_policy.tex}{\newcommand{\rlXrFairSR}{40.3}%
\newcommand{\rlXembDroLatentSR}{28.8}%
\newcommand{\rlXembDroPerheadSR}{18.9}%
\newcommand{\rlXembDroFlowSR}{18.3}%
\newcommand{\rlDeltaXembLatentPerhead}{+13.2}%
\newcommand{\rlDeltaXembDroLatentPerhead}{+9.9}%
\newcommand{\rlDeltaXembDroLatentFlow}{+10.5}%
\newcommand{\rlCatComplexXrFair}{30.6}%
\newcommand{\rlCatModerateXrFair}{35.4}%
\newcommand{\rlCatSimpleXrFair}{45.9}%
\newcommand{\rlPubBimindFiveSR}{49.2}%
\newcommand{\rlPubBimindFiveOpen}{\xmark}%
\newcommand{\rlPubFluxSR}{42.9}%
\newcommand{\rlPubFluxOpen}{\cmark}%
\newcommand{\rlPubCosmosNanoSR}{36.8}%
\newcommand{\rlPubCosmosNanoOpen}{\cmark}%
\newcommand{\rlPubPiFiveSR}{28.0}%
\newcommand{\rlPubPiFiveOpen}{\cmark}%
\newcommand{\rlPubGrootSR}{7.2}%
\newcommand{\rlPubGrootOpen}{\cmark}%
\newcommand{\rlNoRLBimindFive}{\xmark}%
\newcommand{\rlNoRLFlux}{\cmark}%
\newcommand{\rlNoRLOasis}{\cmark}%
\newcommand{\rlNoRLPiFive}{\cmark}%
\newcommand{\rlNoRLDreamZero}{\cmark}%
\newcommand{\rlNoRLCosmosEdge}{\cmark}%
\newcommand{\rlNoRLGroot}{\cmark}%
\newcommand{\rlNoRLCosmosNano}{\cmark}%
\newcommand{\xembSteps}{100{,}000}%
\newcommand{\xembGlobalBatch}{1{,}536}%
\newcommand{\xembDatasets}{17}%
\newcommand{\xembLrPeak}{$2\times10^{-5}$}%
\newcommand{\xembRoboLabPerhead}{16.1}%
\newcommand{\xembRoboLabLatent}{29.3}%
\newcommand{\xembRoboLabDelta}{\rlDeltaXembLatentPerhead}%
\newcommand{\xembRoboCasaAtomicPerhead}{73.9}%
\newcommand{\xembRoboCasaAtomicLatent}{78.3}%
\newcommand{\xembRoboCasaAtomicDelta}{+4.4}%
\newcommand{\xembRoboCasaCompSeenPerhead}{34.4}%
\newcommand{\xembRoboCasaCompSeenLatent}{39.4}%
\newcommand{\xembRoboCasaCompSeenDelta}{+5.0}%
\newcommand{\xembRoboCasaCompUnseenPerhead}{20.0}%
\newcommand{\xembRoboCasaCompUnseenLatent}{27.5}%
\newcommand{\xembRoboCasaCompUnseenDelta}{+7.5}%
\newcommand{\xembRoboTwinPerhead}{34.7}%
\newcommand{\xembRoboTwinZeroShotPerhead}{7.1}%
\newcommand{\xembRoboTwinLatent}{40.9}%
\newcommand{\xembRoboTwinZeroShotLatent}{24.3}%
\newcommand{\xembRoboTwinDelta}{+6.2}%
\newcommand{\xembRoboTwinZeroShotDelta}{+17.2}%
\newcommand{\xembLiberoPerhead}{96.5}%
\newcommand{\xembLiberoLatent}{97.5}%
\newcommand{\xembLiberoDelta}{+1.0}%
\newcommand{\rlGainXrPrinted}{9.4}%
}{}
\IfFileExists{numbers_codec.tex}{\xspaceaddexceptions{\, \% $}

\newcommand{\nDatasets}{19\xspace}  %
\newcommand{\nGPUs}{128\xspace}  %
\newcommand{\clipsPerStep}{2{,}048\xspace}  %
\newcommand{\trainStepsFull}{200{,}000\xspace}  %
\newcommand{\trainSteps}{200k\xspace}  %
\newcommand{\implLoraRank}{64\xspace}  %
\newcommand{\implMaxActionDim}{80\xspace}  %
\newcommand{\implSharedDim}{48\xspace}  %
\newcommand{\implLossVideo}{10\xspace}  %
\newcommand{\implLR}{2\times10^{-4}}  %
\newcommand{\implWarmup}{600\xspace}  %
\newcommand{\dsEpsDroid}{55{,}910\xspace}  %
\newcommand{\dsClipsDroid}{17.23M\xspace}  %
\newcommand{\dsEpsRc}{32{,}043\xspace}  %
\newcommand{\dsClipsRc}{28.59M\xspace}  %
\newcommand{\dsEpsEgo}{--\xspace}  %
\newcommand{\dsClipsEgo}{--\xspace}  %
\newcommand{\dsEpsHg}{36{,}187\xspace}  %
\newcommand{\dsClipsHg}{3.80M\xspace}  %
\newcommand{\dsEpsDojoSim}{3{,}500\xspace}  %
\newcommand{\dsClipsDojoSim}{1.80M\xspace}  %
\newcommand{\dsEpsDojoReal}{1{,}792\xspace}  %
\newcommand{\dsClipsDojoReal}{1.58M\xspace}  %
\newcommand{\dsEpsHtr}{2{,}641\xspace}  %
\newcommand{\dsClipsHtr}{1.88M\xspace}  %
\newcommand{\dsEpsRtw}{2{,}446\xspace}  %
\newcommand{\dsClipsRtw}{0.50M\xspace}  %
\newcommand{\dsEpsLibero}{5{,}558\xspace}  %
\newcommand{\dsClipsLibero}{0.75M\xspace}  %
\newcommand{\dsEpsIntern}{11{,}220\xspace}  %
\newcommand{\dsClipsIntern}{5.53M\xspace}  %
\newcommand{\dsEpsCoin}{6{,}101\xspace}  %
\newcommand{\dsClipsCoin}{$\sim$2.9M\xspace}  %
\newcommand{\dsEpsAgiBot}{6{,}660\xspace}  %
\newcommand{\dsClipsAgiBot}{--\xspace}  %
\newcommand{\dsEpsRtwHg}{2{,}499\xspace}  %
\newcommand{\dsClipsRtwHg}{0.99M\xspace}  %
\newcommand{\dsEpsRmAgilex}{925\xspace}  %
\newcommand{\dsClipsRmAgilex}{--\xspace}  %
\newcommand{\dsEpsRmTienkung}{800\xspace}  %
\newcommand{\dsClipsRmTienkung}{0.45M\xspace}  %
\newcommand{\dsEpsRmUr}{2{,}267\xspace}  %
\newcommand{\dsClipsRmUr}{--\xspace}  %
\newcommand{\dsEpsRmFrankaThree}{2{,}044\xspace}  %
\newcommand{\dsClipsRmFrankaThree}{--\xspace}  %
\newcommand{\dsEpsRmFrankaOne}{46\xspace}  %
\newcommand{\dsClipsRmFrankaOne}{--\xspace}  %
\newcommand{\dsEpsBridge}{5{,}165\xspace}  %
\newcommand{\dsClipsBridge}{$\sim$0.10M\xspace}  %
\newcommand{\latStepOurs}{1.11}
\newcommand{\latActOursMid}{69}%
\newcommand{\latStepCosmosExact}{2.68}
\newcommand{\latActCosmos}{84}
\newcommand{\nsRtOursDir}{0.88}
\newcommand{\nsRtOursOri}{0.53}
\newcommand{\nsRtOursGrip}{90.7}%
\newcommand{\nsCalOursOri}{0.55}
\newcommand{\nsCalOursGrip}{81.9}%
\newcommand{\nsCalOursDirCam}{0.83}
\newcommand{\nsRtUsDir}{0.16}
\newcommand{\nsRtUsOri}{0.01}
\newcommand{\nsRtUsGrip}{86.7}
\newcommand{\nsCalUsDir}{0.29}
\newcommand{\nsCalUsOri}{0.07}
\newcommand{\nsCalUsGrip}{75.0}%
\newcommand{\nsCalOursDirTab}{\nsCalOursDirCam}%
\newcommand{\tfCalLibDirUs}{0.19}
\newcommand{\tfCalLibDirOurs}{0.86}
\newcommand{\tfCalLibOriUs}{0.07}
\newcommand{\tfCalLibOriOurs}{0.56}
\newcommand{\tfCalRcDirUs}{0.36}
\newcommand{\tfCalRcDirOurs}{0.78}
\newcommand{\tfCalRcOriUs}{0.07}
\newcommand{\tfCalRcOriOurs}{0.50}
\newcommand{\tfCalRlDirUs}{0.31}
\newcommand{\tfCalRlDirOurs}{0.81}
\newcommand{\tfCalRlOriUs}{0.08}
\newcommand{\tfCalRlOriOurs}{0.58}
\newcommand{\tfLibRcDirUs}{0.01}
\newcommand{\tfLibRcDirOurs}{0.90}
\newcommand{\tfLibRcOriUs}{$-$0.01}
\newcommand{\tfLibRcOriOurs}{0.68}
\newcommand{\tfLibRlDirUs}{0.08}
\newcommand{\tfLibRlDirOurs}{0.78}
\newcommand{\tfLibRlOriUs}{0.22}
\newcommand{\tfLibRlOriOurs}{0.26}
\newcommand{\tfLibRtwDirUs}{0.08}
\newcommand{\tfLibRtwDirOurs}{0.86}
\newcommand{\tfLibRtwOriUs}{$-$0.03}
\newcommand{\tfLibRtwOriOurs}{0.28}
\newcommand{\tfRcLibDirUs}{0.44}
\newcommand{\tfRcLibDirOurs}{0.77}
\newcommand{\tfRcLibOriUs}{0.12}
\newcommand{\tfRcLibOriOurs}{0.69}
\newcommand{\tfRcRlDirUs}{0.12}
\newcommand{\tfRcRlDirOurs}{0.86}
\newcommand{\tfRcRlOriUs}{0.06}
\newcommand{\tfRcRlOriOurs}{0.41}
\newcommand{\tfRcRtwDirUs}{0.32}
\newcommand{\tfRcRtwDirOurs}{0.68}
\newcommand{\tfRcRtwOriUs}{$-$0.01}
\newcommand{\tfRcRtwOriOurs}{0.50}
\newcommand{\tfRlLibDirUs}{0.27}
\newcommand{\tfRlLibDirOurs}{0.71}
\newcommand{\tfRlLibOriUs}{$-$0.17}
\newcommand{\tfRlLibOriOurs}{0.37}
\newcommand{\tfRlRcDirUs}{0.19}
\newcommand{\tfRlRcDirOurs}{0.90}
\newcommand{\tfRlRcOriUs}{0.19}
\newcommand{\tfRlRcOriOurs}{0.57}
\newcommand{\tfRlRtwDirUs}{0.26}
\newcommand{\tfRlRtwDirOurs}{0.76}
\newcommand{\tfRlRtwOriUs}{0.19}
\newcommand{\tfRlRtwOriOurs}{0.24}
\newcommand{\tfRtLibDirUs}{0.17}
\newcommand{\tfRtLibDirOurs}{0.91}
\newcommand{\tfRtLibOriUs}{0.01}
\newcommand{\tfRtLibOriOurs}{0.54}
\newcommand{\tfRtRcDirUs}{0.15}
\newcommand{\tfRtRcDirOurs}{0.87}
\newcommand{\tfRtRcOriUs}{0.02}
\newcommand{\tfRtRcOriOurs}{0.62}
\newcommand{\tfRtRlDirUs}{0.26}
\newcommand{\tfRtRlDirOurs}{0.84}
\newcommand{\tfRtRlOriUs}{0.00}
\newcommand{\tfRtRlOriOurs}{0.44}
\newcommand{\tfRtwLibDirUs}{$-$0.09}
\newcommand{\tfRtwLibDirOurs}{0.89}
\newcommand{\tfRtwLibOriUs}{0.31}
\newcommand{\tfRtwLibOriOurs}{0.86}
\newcommand{\tfRtwRcDirUs}{0.00}
\newcommand{\tfRtwRcDirOurs}{0.81}
\newcommand{\tfRtwRcOriUs}{$-$0.05}
\newcommand{\tfRtwRcOriOurs}{0.54}
\newcommand{\tfRtwRlDirUs}{$-$0.01}
\newcommand{\tfRtwRlDirOurs}{0.77}
\newcommand{\tfRtwRlOriUs}{$-$0.03}
\newcommand{\tfRtwRlOriOurs}{0.78}
\newcommand{\rcAbsVidOwn}{4.3}
\newcommand{\rcAbsActOwn}{4.0}
\newcommand{\rcAbsVidNear}{17.4}
\newcommand{\rcAbsActNear}{29.0}
\newcommand{\rcAbsVidFar}{17.9}
\newcommand{\rcAbsActFar}{33.0}
\newcommand{\rcAbsVidNone}{13.2}
\newcommand{\rcAbsActNone}{24.6}
\newcommand{\rcStepVidA}{5.7}
\newcommand{\rcStepActA}{5.8}
\newcommand{\rcStepVidB}{5.0}
\newcommand{\rcStepActB}{4.8}
\newcommand{\rcStepVidC}{4.6}
\newcommand{\rcStepActC}{4.3}
\newcommand{\rcStepVidD}{4.3}
\newcommand{\rcStepActD}{4.0}
}{}

\newcommand{\pwNineteenThrSR}{49.7}%
\newcommand{\lbSizeBimindFive}{8B}
\newcommand{\lbSimpleBimindFive}{51.6}
\newcommand{\lbModerateBimindFive}{52.6}
\newcommand{\lbComplexBimindFive}{32.4}
\newcommand{\lbSizeOasis}{$>$16B}
\newcommand{\lbSROasis}{39.0}
\newcommand{\lbSimpleOasis}{41.4}
\newcommand{\lbModerateOasis}{37.9}
\newcommand{\lbComplexOasis}{32.4}
\newcommand{\lbScoreOasis}{53.7}
\newcommand{\lbOpenOasis}{\xmark}
\newcommand{\lbSizeDreamZero}{14B}
\newcommand{\lbSRDreamZero}{25.7}
\newcommand{\lbSimpleDreamZero}{26.1}
\newcommand{\lbModerateDreamZero}{30.0}
\newcommand{\lbComplexDreamZero}{14.1}
\newcommand{\lbScoreDreamZero}{39.8}
\newcommand{\lbOpenDreamZero}{\cmark}
\newcommand{\lbSizeCosmosEdge}{4B}
\newcommand{\lbSRCosmosEdge}{22.9}
\newcommand{\lbSimpleCosmosEdge}{25.6}
\newcommand{\lbModerateCosmosEdge}{23.3}
\newcommand{\lbComplexCosmosEdge}{11.8}
\newcommand{\lbScoreCosmosEdge}{--}
\newcommand{\lbOpenCosmosEdge}{\cmark}
\newcommand{\lbSizeFlux}{7B}
\newcommand{\lbSimpleFlux}{49.1}
\newcommand{\lbModerateFlux}{39.2}
\newcommand{\lbComplexFlux}{28.2}
\newcommand{\lbSizePiFive}{3.3B}
\newcommand{\lbSimplePiFive}{29.7}
\newcommand{\lbModeratePiFive}{31.5}
\newcommand{\lbComplexPiFive}{13.5}
\newcommand{\lbSizeGroot}{3B}
\newcommand{\lbSimpleGroot}{8.8}
\newcommand{\lbModerateGroot}{7.9}
\newcommand{\lbComplexGroot}{0.0}
\newcommand{\lbSizeCosmosNano}{16B}
\newcommand{\lbSimpleCosmosNano}{40.6}
\newcommand{\lbModerateCosmosNano}{35.4}
\newcommand{\lbComplexCosmosNano}{25.3}
\newcommand{\sizeXrOne}{5B}
\newcommand{\pwTierSimple}{53.6}
\newcommand{\pwTierModerate}{48.2}
\newcommand{\pwTierComplex}{38.2}%
\newcommand{\sizeOurs}{5B (+16B$^{\ast}$)}%
\newcommand{\lmNNCross}{88}
\newcommand{\lmNNWithin}{94}
\newcommand{\mtOwnDirOurs}{1.00}
\newcommand{\mtOwnGripOurs}{99.8}
\newcommand{\mtOwnDirUs}{0.97}
\newcommand{\mtOwnGripUs}{99.5}
\newcommand{\lyAsO}{0.627}
\newcommand{\lyAuO}{0.556}
\newcommand{\lyRsO}{0.686}
\newcommand{\lyRuO}{0.904}
\newcommand{\lyCO}{0.320}
\newcommand{\lyVO}{0.253}%
\newcommand{\lyAsJ}{0.790}
\newcommand{\lyAuJ}{0.715}
\newcommand{\lyRsJ}{0.806}
\newcommand{\lyRuJ}{1.214}%
\newcommand{\lyAsD}{0.891}
\newcommand{\lyAuD}{0.802}
\newcommand{\lyRsD}{0.807}
\newcommand{\lyRuD}{1.349}%
\newcommand{\lyAsU}{0.828}
\newcommand{\lyAuU}{0.719}
\newcommand{\lyRsU}{0.808}
\newcommand{\lyRuU}{1.155}
\newcommand{\lyCU}{0.554}
\newcommand{\lyVU}{0.576}%
\newcommand{\scOurs}{64.7}%
\newcommand{\scXrFair}{56.7}%
\newcommand{\rlPubBimindFiveScoreLB}{--}%
\newcommand{\rlPubFluxScoreLB}{--}%
\newcommand{\rlPubCosmosNanoScoreLB}{51.9}%
\newcommand{\rlPubPiFiveScoreLB}{43.4}%
\newcommand{\rlPubGrootScoreLB}{17.1}%
\newcommand{\rhLatSR}{23.6}%
\newcommand{\rhPerSR}{18.9}%
\newcommand{\lyCJ}{0.415}%
\newcommand{\lyVJ}{0.451}%
\newcommand{\lyCD}{0.509}%
\newcommand{\lyVD}{0.592}%
\newcommand{\lyAsLa}{0.990}%
\newcommand{\lyAuLa}{0.855}%
\newcommand{\lyRsLa}{1.023}%
\newcommand{\lyRuLa}{1.351}%
\newcommand{\lyCLa}{0.682}%
\newcommand{\lyVLa}{0.973}%
\newcommand{\lyAsLd}{0.684}%
\newcommand{\lyAuLd}{0.568}%
\newcommand{\lyRsLd}{0.798}%
\newcommand{\lyRuLd}{1.085}%
\newcommand{\lyCLd}{0.463}%
\newcommand{\lyVLd}{0.586}%
\newcommand{\lyAsVx}{0.919}%
\newcommand{\lyAuVx}{0.782}%
\newcommand{\lyRsVx}{0.965}%
\newcommand{\lyRuVx}{1.284}%
\newcommand{\lyCVx}{0.552}%
\newcommand{\lyVVx}{0.815}%
\newcommand{\lyAsUv}{0.927}%
\newcommand{\lyAuUv}{0.789}%
\newcommand{\lyRsUv}{0.971}%
\newcommand{\lyRuUv}{1.293}%
\newcommand{\lyCUv}{0.571}%
\newcommand{\lyVUv}{0.800}%
\newcommand{\mtOwnOriOurs}{0.99}
\newcommand{\mtOwnOriUs}{0.93}
\newcommand{\tqRlDirUs}{0.20}
\newcommand{\tqRlDirOurs}{0.94}
\newcommand{\tqRlOriUs}{0.02}
\newcommand{\tqRlOriOurs}{0.77}
\newcommand{\tqRlGripUs}{78.5}
\newcommand{\tqRlGripOurs}{93.5}
\newcommand{\tqRcDirUs}{0.46}
\newcommand{\tqRcDirOurs}{0.93}
\newcommand{\tqRcOriUs}{0.10}
\newcommand{\tqRcOriOurs}{0.60}
\newcommand{\tqRcGripUs}{85.0}
\newcommand{\tqRcGripOurs}{87.2}
\newcommand{\tqRtwDirUs}{0.16}
\newcommand{\tqRtwDirOurs}{0.89}
\newcommand{\tqRtwOriUs}{$-$0.01}
\newcommand{\tqRtwOriOurs}{0.78}
\newcommand{\tqRtwGripUs}{82.5}
\newcommand{\tqRtwGripOurs}{91.8}
\newcommand{\tqLibDirUs}{0.62}
\newcommand{\tqLibDirOurs}{0.99}
\newcommand{\tqLibOriUs}{0.41}
\newcommand{\tqLibOriOurs}{0.89}
\newcommand{\tqLibGripUs}{86.2}
\newcommand{\tqLibGripOurs}{97.2}
\newcommand{\tqCamThirtyDirUs}{0.47}
\newcommand{\tqCamThirtyDirOurs}{0.90}
\newcommand{\tqCamThirtyOriUs}{0.21}
\newcommand{\tqCamThirtyOriOurs}{0.82}
\newcommand{\tqCamThirtyGripUs}{90.9}
\newcommand{\tqCamThirtyGripOurs}{93.5}
\newcommand{\tqCamSixtyDirUs}{0.42}
\newcommand{\tqCamSixtyDirOurs}{0.73}
\newcommand{\tqCamSixtyOriUs}{0.14}
\newcommand{\tqCamSixtyOriOurs}{0.48}
\newcommand{\tqCamSixtyGripUs}{89.9}
\newcommand{\tqCamSixtyGripOurs}{92.5}
\newcommand{\tqRtrDirUs}{0.08}
\newcommand{\tqRtrDirOurs}{0.82}
\newcommand{\tqRtrOriUs}{0.06}
\newcommand{\tqRtrOriOurs}{0.53}
\newcommand{\tqRtrGripUs}{86.3}
\newcommand{\tqRtrGripOurs}{90.0}

\renewcommand{\dsEpsDroid}{55{,}879\xspace}
\renewcommand{\dsEpsEgo}{314{,}772\xspace}
\renewcommand{\dsClipsEgo}{73.24M\xspace}
\renewcommand{\dsClipsCoin}{2.91M\xspace}
\renewcommand{\dsClipsAgiBot}{1.51M\xspace}
\renewcommand{\dsClipsRmAgilex}{0.47M\xspace}
\renewcommand{\dsClipsRmUr}{0.27M\xspace}
\renewcommand{\dsClipsRmFrankaThree}{0.29M\xspace}
\renewcommand{\dsClipsRmFrankaOne}{6.81K\xspace}
\renewcommand{\dsEpsBridge}{5{,}148\xspace}
\renewcommand{\dsClipsBridge}{0.10M\xspace}
\newcommand{\spAblOursX}{49.2}
\newcommand{\spAblOursQ}{32.1}
\newcommand{\spAblDinoX}{49.0}
\newcommand{\spAblDinoXD}{$-$0.2}
\newcommand{\spAblDinoQ}{30.6}
\newcommand{\spAblDinoQD}{$-$1.5}
\newcommand{\spAblMlpX}{31.7}
\newcommand{\spAblMlpXD}{$-$17.5}
\newcommand{\spAblMlpQ}{0.4}
\newcommand{\spAblMlpQD}{$-$31.7}
\newcommand{\spAblTasks}{120}
\newcommand{\spAblEpisodes}{1{,}200}
\newcommand{\spAblTeacherSteps}{100{,}000}
\newcommand{\spAblDinoEncSize}{63M}
\newcommand{\spAblMlpBankSize}{52M}
\newcommand{\spAblStudentSteps}{30{,}000}
\newcommand{\spDroidPolicyBatch}{1{,}280}
\newcommand{\spVlaHeadLrMult}{5}
\newcommand{\spSdTfFull}{44.8}
\newcommand{\spSdFlowFull}{43.0}
\newcommand{\spSdBenchCalls}{40}
\newcommand{\spWamNoEncSR}{51.4}
\newcommand{\spWamNoEncTime}{0.555}
\newcommand{\spWamNoEncAction}{34.7}
\newcommand{\spReconTrainSets}{7}
\newcommand{\spReconHeldSplits}{4}
\newcommand{\spReconWindows}{40}
\newcommand{\spReconHumanWindows}{80}
\newcommand{\spSdBenchTf}{0.561}
\newcommand{\spSdBenchTfAction}{35.0}
\newcommand{\spSdBenchFlow}{0.585}
\newcommand{\spSdBenchFlowAction}{36.5}
\newcommand{\spEgdLibDirUs}{0.08}
\newcommand{\spEgdLibOriUs}{0.04}
\newcommand{\spEgdLibDirOurs}{0.61}
\newcommand{\spEgdLibOriOurs}{0.15}
\newcommand{\spEgdRcDirUs}{0.07}
\newcommand{\spEgdRcOriUs}{$-$0.04}
\newcommand{\spEgdRcDirOurs}{0.64}
\newcommand{\spEgdRcOriOurs}{0.46}
\newcommand{\spEgdRlDirUs}{0.05}
\newcommand{\spEgdRlOriUs}{$-$0.03}
\newcommand{\spEgdRlDirOurs}{0.71}
\newcommand{\spEgdRlOriOurs}{0.29}
\newcommand{\spEgdRtwDirUs}{0.04}
\newcommand{\spEgdRtwOriUs}{0.09}
\newcommand{\spEgdRtwDirOurs}{0.55}
\newcommand{\spEgdRtwOriOurs}{0.47}
\newcommand{\spEgdPoolDir}{+0.49}
\newcommand{\spRtZsDir}{0.69}
\newcommand{\spRtZsOri}{0.07}
\newcommand{\spRtZsPos}{13.1}
\newcommand{\spRtZsRot}{27.0}
\newcommand{\spRtSmallDir}{0.95}
\newcommand{\spRtSmallOri}{0.84}
\newcommand{\spRtSmallPos}{3.7}
\newcommand{\spRtSmallRot}{8.2}
\newcommand{\spRtFullDir}{0.97}
\newcommand{\spRtFullOri}{0.87}
\newcommand{\spRtFullPos}{2.8}
\newcommand{\spRtFullRot}{7.0}
\newcommand{\spRtWindows}{598}
\newcommand{\spArxCleanZsDir}{0.89}
\newcommand{\spArxCleanZsOri}{0.89}
\newcommand{\spArxCleanZsPos}{2.8}
\newcommand{\spArxCleanZsRot}{5.4}
\newcommand{\spArxCleanFtDir}{0.92}
\newcommand{\spArxCleanFtOri}{0.91}
\newcommand{\spArxCleanFtPos}{1.9}
\newcommand{\spArxCleanFtRot}{3.8}
\newcommand{\spArxRandZsDir}{0.89}
\newcommand{\spArxRandZsOri}{0.87}
\newcommand{\spArxRandZsPos}{2.9}
\newcommand{\spArxRandZsRot}{5.3}
\newcommand{\spArxRandFtDir}{0.92}
\newcommand{\spArxRandFtOri}{0.90}
\newcommand{\spArxRandFtPos}{2.1}
\newcommand{\spArxRandFtRot}{4.0}
\newcommand{\spSimCokeVmFour}{64.7}
\newcommand{\spSimCokeVmRt}{86.7}
\newcommand{\spSimCokeVmPub}{85.7}
\newcommand{\spSimCokeVaFour}{60.4}
\newcommand{\spSimCokeVaRt}{90.2}
\newcommand{\spSimCokeVaPub}{89.8}
\newcommand{\spSimNearVmFour}{48.8}
\newcommand{\spSimNearVmRt}{40.0}
\newcommand{\spSimNearVmPub}{44.2}
\newcommand{\spSimNearVaFour}{61.0}
\newcommand{\spSimNearVaRt}{45.8}
\newcommand{\spSimNearVaPub}{50.0}
\newcommand{\spSimDrawerVmFour}{74.1}
\newcommand{\spSimDrawerVmRt}{72.7}
\newcommand{\spSimDrawerVmPub}{73.0}
\newcommand{\spSimDrawerVaFour}{61.9}
\newcommand{\spSimDrawerVaRt}{34.1}
\newcommand{\spSimDrawerVaPub}{32.3}
\newcommand{\spSimAppleVmFour}{92.6}
\newcommand{\spSimAppleVmRt}{12.0}
\newcommand{\spSimAppleVmPub}{6.5}
\newcommand{\spSimAppleVaFour}{94.7}
\newcommand{\spSimAppleVaRt}{3.2}
\newcommand{\spSimAppleVaPub}{2.6}
\newcommand{\spSimAllFour}{65.2}
\newcommand{\spSimAllRt}{57.6}
\newcommand{\spSimDecHundredEpisodes}{100}
\newcommand{\spSimDecFullEpisodes}{83{,}148}
\newcommand{\spSimDecHundredSR}{60.8}
\newcommand{\spPtAtomicLRc}{79.4}
\newcommand{\spPtAtomicPRc}{75.6}
\newcommand{\spPtAtomicLGain}{$-$1.1}
\newcommand{\spPtAtomicPGain}{$-$1.7}
\newcommand{\spPtAtomicDid}{+0.6}
\newcommand{\spPtCompSeenLRc}{33.1}
\newcommand{\spPtCompSeenPRc}{28.1}
\newcommand{\spPtCompSeenLGain}{+6.3}
\newcommand{\spPtCompSeenPGain}{+6.3}
\newcommand{\spPtCompSeenDid}{0.0}
\newcommand{\spPtCompUnseenLRc}{18.8}
\newcommand{\spPtCompUnseenPRc}{19.4}
\newcommand{\spPtCompUnseenLGain}{+8.8}
\newcommand{\spPtCompUnseenPGain}{+0.6}
\newcommand{\spPtCompUnseenDid}{+8.1}
\newcommand{\spPtRcSteps}{32{,}500}
\newcommand{\spSdParams}{15M}
\newcommand{\spPtRcPasses}{7}
\newcommand{\spEgdClips}{100}
\newcommand{\spRtSmallSteps}{500}
\newcommand{\spRtSmallEpisodes}{300}
\newcommand{\spNewFtSteps}{4{,}000}
\newcommand{\spArxMoveMin}{1}
\newcommand{\spArxCleanCount}{346}
\newcommand{\spArxRandCount}{360}
\newcommand{\spSimExecShort}{4}
\newcommand{\spSimEpisodes}{2{,}586}
\newcommand{\spSimPolicySteps}{15{,}000}
\newcommand{\spDecSweepSteps}{2{,}000}
\newcommand{\spCubeOrders}{24}
\newcommand{\spCubeHeldOrders}{4}
\newcommand{\spCubeFtSteps}{4{,}000}
\newcommand{\spCubeMainEpisodes}{40}
\newcommand{\spUmapWindows}{503}
\newcommand{\spUmapChancePct}{16.2}
\newcommand{\spTransferLibDemos}{80}
\newcommand{\spTransferLibDemoTasks}{8}
\newcommand{\spTransferLibDemoSeeds}{4}
\newcommand{\spTransferLibClips}{100}
\newcommand{\spTransferLibClipTasks}{6}
\newcommand{\spCubeStdVideos}{96}
\newcommand{\spCubeStdRbgyOfficialBefore}{7}
\newcommand{\spCubeStdRbgyOfficialAfter}{38}
\newcommand{\spCubeStdBrygOfficialBefore}{3}
\newcommand{\spCubeStdBrygOfficialAfter}{37}
\newcommand{\spCubeStdByrgOfficialBefore}{2}
\newcommand{\spCubeStdByrgOfficialAfter}{38}
\newcommand{\spCubeStdGybrBefore}{0}
\newcommand{\spCubeStdGybrAfter}{29}
\newcommand{\spCubeStdGrybBefore}{0}
\newcommand{\spCubeStdGrybAfter}{34}
\newcommand{\spCubeStdRbgyCustomBefore}{1}
\newcommand{\spCubeStdRbgyCustomAfter}{37}
\newcommand{\spCubeStdBrygCustomBefore}{3}
\newcommand{\spCubeStdBrygCustomAfter}{37}
\newcommand{\spCubeStdByrgCustomBefore}{5}
\newcommand{\spCubeStdByrgCustomAfter}{16}

\AtBeginEnvironment{tikzpicture}{\fontfamily{ptm}\selectfont}

\definecolor{cvprblue}{rgb}{0.21,0.49,0.74}

\title{LAXE: Learning a Unified Latent Action Space across Embodiments}

\author[1]{Xinxuan Lu}
\author[2,\dagger]{Zhe Wang}
\author[2,\dagger]{Shanlin Sun}
\author[2]{Yuanhao Zhai}
\author[2]{Wenyi Wu}
\author[2]{Mengmeng Xu}
\author[2]{Wei Liu}
\author[1]{Charless Fowlkes}
\affiliation[1]{University of California, Irvine}
\affiliation[2]{Meta}
\contribution[\dagger]{Project lead}
\date{\today}
\metadata[Project page]{\url{https://facebookresearch.github.io/laxe/}}

\abstract{%
Training one robot policy on data from robots with different action spaces and human videos without actions at all is difficult.
Prior work keeps a separate action head for each robot, or learns latent actions from video that still need a decoder trained for each robot.
We instead learn a cross-embodiment latent action space for all of them by training a latent action encoder and adapting a \emph{world action model} (WAM) as its decoder.
The encoder compresses video frames of any embodiment into latents, and the WAM decodes the latents into videos and embodiment-specific actions.
The learned latents represent actions better than those of previous latent action models, and they transfer across camera viewpoints and embodiments, from one robot to another and even from hand videos we recorded at home to robots.
A latent policy that only predicts these latents outperforms the open-source state of the art on RoboLab-120.
We also demonstrate that one shared latent head scales up to multi-embodiment pretraining and performs better than per-embodiment action heads.
Together, these results point to a simple recipe for robot learning: learn the latent action space first, train latent policies in it on data from any robot or human, and let the general decoder turn latents into any robot's actions.
}

\begin{document}
\maketitle
\begin{figure}[h!]
\centering
\input{figs/fig1_teaser_body}
\end{figure}

\section{Introduction}
\label{sec:intro}
\IfFileExists{figs/fig_paradigms.tex}{\makeatletter\providecommand{\paradigmsHGref}{\@ifundefined{r@sec:exp_human}{}{ (\cref{sec:exp_human})}}\makeatother
\begin{figure*}[t]
\centering
\includegraphics[width=\textwidth]{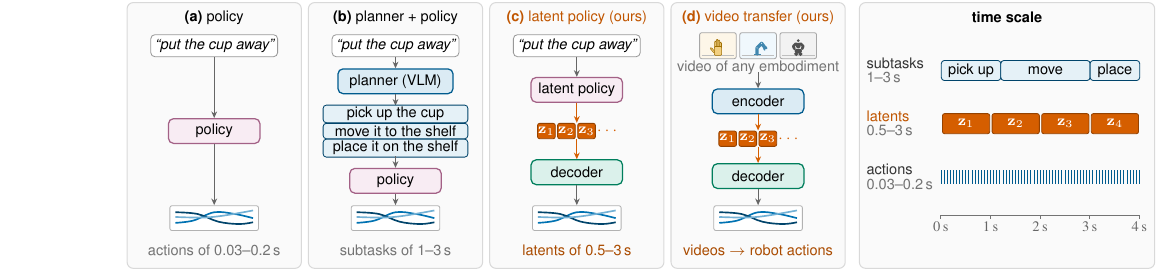}
\caption{\textbf{Ways to turn an instruction into actions.}
(a)~An end-to-end policy (\eg, a VLA) outputs one action per control step (0.03--0.2\,s).
(b)~A planner writes language subtasks of 1--3\,s~\citep{shi2025hirobot} for a low-level policy.
(c)~Our latent policy predicts one latent action of 0.5--3\,s, which the decoder turns into actions.
(d)~Our encoder reads a video of any embodiment, such as a human hand, and the decoder turns its latents into robot actions\paradigmsHGref. Right: latents (0.5--3\,s) sit between subtasks (1--3\,s) and actions (0.03--0.2\,s); like subtasks they are compact and shared by all embodiments, but the decoder turns them directly into actions.}
\label{fig:paradigms}
\end{figure*}
}{}

Robot learning improves with data, and existing data are spread across many bodies.
Yet every robot speaks its own action language, from the joint targets and gripper of a single arm to the many channels of a humanoid, and each dataset records them in its own coordinate systems and cameras.
Moreover, video of people using their hands carries no robot actions at all.
Thus, an action space that unifies all embodiments would be essential if we want one policy model to learn from all these sources.

Two lines of work approach this goal from opposite ends.
\emph{Cross-embodiment policies} share a backbone across robots but keep embodiment-specific heads or pad all actions into one vector~\citep{octo2024,black2024pi0,bjorck2025gr00t}, so their output space stays fragmented and human video enters only through retargeted hand poses or separately learned pseudo-actions.
\emph{Latent action models} instead infer an action-like latent from video with an encoder trained jointly with a decoder that reconstructs the next frame from it~\citep{bruce2024genie,ye2024lapa,kim2025uniskill}.
This makes action-free video usable, but the decoder outputs pixels only~\citep{gao2025adaworld,wang2025colaworld} and is often discarded after training, so the latent explains appearance changes or optical flow rather than semantic motion, and each robot needs a separately fine-tuned action decoder~\citep{bu2025univla}, which does not generalize to other embodiments or even to new scenes.
Other policies pretrain on latent targets but drop them in fine-tuning and again train per-embodiment action heads for inference~\citep{ye2024lapa,bjorck2025gr00t}.

Our observation is that a recent class of generative models already solves part of this problem: producing executable actions for many different embodiments.
\emph{World action models} (WAMs)~\citep{cosmos3,ye2026dreamzero,bfl2026flux3action} generate video and robot actions jointly from the current observation; Cosmos3~\citep{cosmos3}, for example, has learned action-grounded dynamics for many robots and human hands from large video and robot corpora.
Given a latent action in place of its text instruction, a WAM becomes a latent action decoder shared by all these embodiments.

\looseness=-1 We therefore propose an encoder-decoder that adapts a vision-language model (VLM) as the encoder and a WAM as the decoder (\cref{fig:teaser}).
The VLM encodes a clip of video frames into a latent action token, and the WAM decodes it into video and actions.
Because the decoder already sees the current frame and state, the latent only has to encode what changes: the intended motion.
The video target lets the model learn from videos without action labels, such as human videos, while the action target grounds the same latents in executable control for the different embodiments in the training mixture.
The same decoder that shapes the latent during training also executes it at test time.
Unlike an end-to-end policy that outputs each robot's own actions, or a planner whose language subtasks need labels~\citep{shi2025hirobot}, a latent policy trained in this space predicts latent actions, which come directly from demonstrations and share one space across robots (\cref{fig:paradigms}).

\IfFileExists{figs/fig2_arch.tex}{\begin{figure*}[t]
\centering
\includegraphics[width=\textwidth]{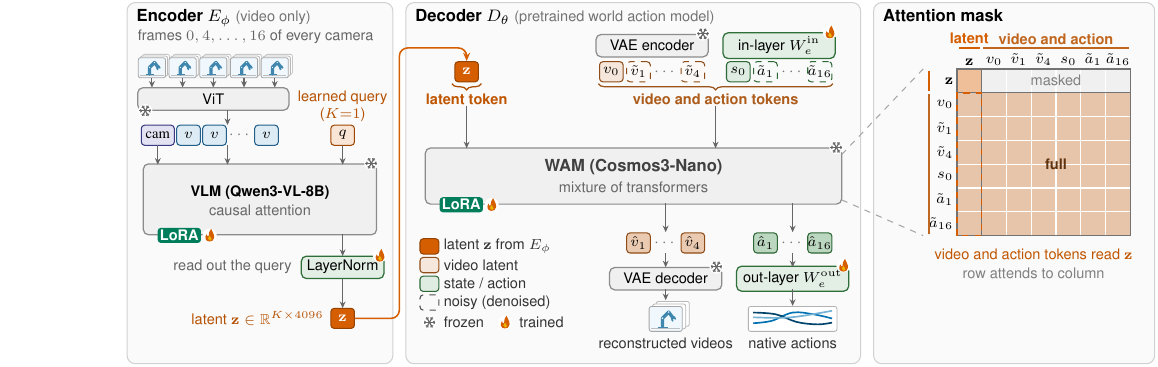}
\caption{\textbf{Encoder and decoder.}
\emph{Left:} the encoder $\enc$ (Qwen3-VL-8B~\citep{qwen3vl}) reads a video as sampled image frames, together with $K$ query tokens, and outputs the latent $\z$ ($K{=}1$ in our model).
\emph{Middle:} the decoder $\dec$ (Cosmos3-Nano~\citep{cosmos3}) reads the latent $\z$, the clean first frame $v_0$ and the state $s_0$, and decodes $\z$ into the clip's videos and native actions.
The two are trained jointly. Trainable: LoRA on both attention layers; the encoder's query tokens and output LayerNorm; the decoder's embodiment-specific action layers $W_e$, input and output adapters and timestep embedding. All other weights stay frozen.
\emph{Right:} video and action tokens attend to all tokens, while $\z$ only attends to itself.}
\label{fig:arch}
\end{figure*}
}{}

In summary, our contributions are:
\begin{itemize}[leftmargin=*,itemsep=1pt,topsep=2pt]
  \item We introduce a framework that learns a unified latent action space across embodiments, with a vision-language encoder and a world-action-model decoder trained jointly on video and actions from \nDatasets{} robot and human datasets.
  \item We demonstrate that training robot policies in the latent action space is better than in per-embodiment action spaces. Our latent policy surpasses state-of-the-art open-source models on RoboLab-120~\citep{robolab} and also scales up to multi-embodiment pretraining.
  \item We show that the learned latents represent actions better than prior latent action models and transfer across camera views and embodiments, from robot to robot and from human to robots.
\end{itemize}

\section{Related work}
\label{sec:related}

\paragraph{Robot policy models.}
End-to-end policies map observations and an instruction directly to actions; vision-language-action models (VLAs) fine-tune a vision-language model to output actions at each control step or in short chunks~\citep{kim2024openvla,black2024pi0,bjorck2025gr00t,xr1}.
Hierarchical policies add a VLM planner that writes language subtasks for a low-level policy~\citep{shi2025hirobot,intelligence2025pi05}; this needs subtask labels, and the low-level policy still outputs each robot's actions.
Policies built on latent actions fall into two families.
In the first, the latent is only a pretraining target: a VLA learns to predict pseudo actions or latent actions, and the latent head is then replaced by action heads fine-tuned for each robot~\citep{ye2024lapa,bjorck2025gr00t,xiang2026laptscale,zhao2026rynnvla}.
In the second, the policy outputs latents at test time and a separately trained module turns them into actions: a small decoder or action head trained for each robot~\citep{bu2025univla,liang2025clam,yao2026unilap,alvarez2026similarity,chen2025villax,bu2025agibot}.
In contrast, we learn a latent action space with a unified decoder that works on multiple embodiments.
Our latent policy therefore needs neither subtask labels nor a robot-specific head and outputs the same kind of latent for every embodiment.

\paragraph{World models and world action models.}
Video generators serve as policies through inverse dynamics or video-prediction pretraining~\citep{du2023unipi,wu2024gr1}; joint video-action models~\citep{li2025uva,zhu2025uwm,liao2025genieenvisioner,kim2026cosmospolicy} denoise frames and actions together; Cosmos3~\citep{cosmos3} trains world action models (WAMs) across embodiments, Motus~\citep{bi2025motus} uses optical-flow latents as pseudo-actions, and LAWA~\citep{li2026intention} and GeoLAM~\citep{xie2026geolam} co-generate latent actions inside a single-robot WAM.
In all of these the WAM is the policy, simulator or planner; building on its ability to generate video and actions jointly, we adapt a WAM as the decoder of compact video-derived latent actions.

\paragraph{Latent action learning.}
Genie~\citep{bruce2024genie} and LAPO~\citep{schmidt2024lapo} infer actions from unlabeled video by training an inverse-dynamics encoder jointly with a decoder that reconstructs the next frame from the latent; later work scales this to robot and human video~\citep{ye2024lapa,chen2024igor,chen2025moto,bu2025univla}.
Other action representations (action codes, tokens or latents) are learned from video and actions jointly~\citep{fan2026xr1,zheng2025uniact,lv2026skeleton,nikulin2025supervision} or from actions alone~\citep{pertsch2025fast}.
In the video-only methods, the decoder is an image or video generator that outputs pixels only~\citep{gao2025adaworld,gao2026dreamdojo,wang2025colaworld,rynnworld2026,kim2025uniskill}; UniSkill~\citep{kim2025uniskill}, for example, regenerates the later frame with an image-editing diffusion model and trains a separate policy for each robot to predict its actions from the latent.
Most of these methods train the encoder first and only afterwards train an action head or decoder for each robot.
In contrast, our decoder is a WAM that decodes the latent into the video and native actions, so the latent is grounded in control as well as appearance for all embodiments.

\paragraph{Cross-embodiment and human-to-robot transfer.}
\looseness=-1 Multi-robot policies output each robot's actions through a separate head or prompt~\citep{octo2024,wang2024hpt,doshi2024crossformer,bjorck2025gr00t,zheng2025xvla} or pad all robots' actions into one vector~\citep{liu2024rdt,black2024pi0,intelligence2025pi05}.
Human videos are mostly routed through retargeted hand poses~\citep{kareer2025egomimic,yang2025egovla,lepert2025phantom} or point tracks and object flow~\citep{wen2024atm,xu2024im2flow2act}, condition a robot policy with paired data~\citep{jain2024vid2robot,bharadhwaj2025gen2act}, or are fed to a WAM as context~\citep{zerowam,chen2026host,park2026watch}; skill-latent methods share a latent across humans and robots but execute it with robot-specific policies~\citep{wang2023mimicplay,xu2023xskill,park2026h2rb}.
Instead, we encode raw robot and human video into one latent action space without tracking, retargeting or human-robot correspondence, and one WAM decoder turns it into actions of any embodiment.

\section{Method}
\label{sec:method}

We jointly train a latent action encoder and a world action model (WAM) as its decoder on many embodiments (\cref{fig:arch,sec:encdec}).
With both frozen, they serve three downstream applications (\cref{sec:apps}): latent policies, multi-embodiment pretraining, and cross-embodiment transfer.

\subsection{Problem setup}
\label{sec:setup}
We are given datasets $\{\mathcal{D}_e\}_{e\in\mathcal{E}}$ from embodiments $\mathcal{E}$: robots of different morphologies and human hands.
A sample is a clip $\obs_{0:T}$ of $T{+}1$ frames from the cameras of embodiment $e$, the proprioceptive state $\st_0$ and, where recorded, the actions $\act_{1:T}\in\mathbb{R}^{T\times d_e}$ in its native action space; human video carries no robot actions.
We seek an encoder $\enc$ that maps a clip to a latent $\z=\enc(\obs_{0:T})\in\mathbb{R}^{K\times d}$ from pixels only, and a decoder $\dec$ that reproduces the clip from its first frame, state, embodiment and latent:
\begin{equation}
  (\obs_{1:T},\,\act_{1:T}) \sim p_\theta\big(\,\cdot \mid \obs_0,\ \st_0,\ e,\ \z\,\big).
  \label{eq:decoder}
\end{equation}
Because $\obs_0$ and $\st_0$ are given, $\z$ only needs to describe what \emph{changes} over the clip---the motion---rather than the scene.

\subsection{Latent action encoder-decoder}
\label{sec:encdec}
Unlike prior latent action models, whose decoders are only trained on pixels or a specific robot action space, our decoder, adapted from a WAM, decodes the latent into video and native actions and also executes it at inference.

\paragraph{Encoder.}\label{sec:enc}
$\enc$ is initialized from a vision-language model (VLM) and adapted with LoRA~\citep{hu2022lora}.
We subsample a few key frames from the multi-view or single-view video clip and feed them to the VLM as images, with spatio-temporal positions and the camera names: no actions, proprioception or instruction, so it applies to different robot and human videos alike.
Starting from a VLM rather than an image or video model lets the latent build on semantic visual features rather than on low-level pixel motion such as optical flow.
$K$ learned query tokens are appended, and their final hidden states, layer-normalized, form the continuous latent $\z\in\mathbb{R}^{K\times d}$.
We use one latent token per clip ($K{=}1$).

\paragraph{Decoder.}\looseness=-1 \label{sec:dec}
$\dec$ is initialized from a WAM, a model that jointly generates videos and actions with flow matching~\citep{liu2023flow,lipman2023flow} from the current frame, the robot state, an embodiment identifier and a text instruction.
We adapt it from a generative model to a latent decoder by replacing the WAM's text input with the latent tokens.

\providecommand{\noSimNo}{\xmark}\providecommand{\exdata}[1]{\ifx#1\noSimNo\cmark\else\xmark\fi}\providecommand{\noexdata}[1]{#1}%
\providecommand{\gr}[1]{{\leavevmode\color{black!45}\hypersetup{citecolor=black!45}#1}}
\begin{table*}[t]
\centering
\caption{\textbf{RoboLab-120.} Success rate (SR, \%) overall and by task difficulty, and mean task progress (score). Size: model parameters (ours: latent VLA + decoder$^{\ast}$; $^{\ast}$not used in policy training); Open: released weights; No RoboLab data: the policy is trained without RoboLab data (bold: best among them). All baseline results are from the leaderboard~\citep{robolab} except Xiaomi-Robotics-1$^\dagger$ (fine-tuned by us on DROID). Ours outperforms FLUX 3 Action, the best open-source policy, on every difficulty tier.}
\label{tab:robolab}
\footnotesize
\setlength{\tabcolsep}{3.5pt}%
\begin{tabular}{@{}>{\raggedright\arraybackslash}p{4.15cm} l c c c *{5}{c}@{}}%
\toprule
 & & & & & & \multicolumn{3}{c}{SR by difficulty} & \\
\cmidrule(lr){7-9}
Policy & Type & Size & Open & \begin{tabular}[c]{@{}c@{}}No RoboLab\\data\end{tabular} & SR & Simple & Moderate & Complex & Score \\
\midrule
BiMind v0.5~\citep{robolab} & VLA & \lbSizeBimindFive & \rlPubBimindFiveOpen & \rlNoRLBimindFive & \rlPubBimindFiveSR & \lbSimpleBimindFive & \lbModerateBimindFive & \lbComplexBimindFive & \rlPubBimindFiveScoreLB \\
\midrule%
FLUX 3 Action~\citep{bfl2026flux3action} & WAM & \lbSizeFlux & \rlPubFluxOpen & \rlNoRLFlux & \rlPubFluxSR & \lbSimpleFlux & \lbModerateFlux & \lbComplexFlux & \rlPubFluxScoreLB \\
OASIS WAM~\citep{robolab} & VLM+WAM & \lbSizeOasis & \lbOpenOasis & \rlNoRLOasis & \lbSROasis & \lbSimpleOasis & \lbModerateOasis & \lbComplexOasis & \lbScoreOasis \\%
$\pi_{0.5}$~\citep{intelligence2025pi05} & VLA & \lbSizePiFive & \rlPubPiFiveOpen & \rlNoRLPiFive & \rlPubPiFiveSR & \lbSimplePiFive & \lbModeratePiFive & \lbComplexPiFive & \rlPubPiFiveScoreLB \\
DreamZero~\citep{ye2026dreamzero} & WAM & \lbSizeDreamZero & \lbOpenDreamZero & \rlNoRLDreamZero & \lbSRDreamZero & \lbSimpleDreamZero & \lbModerateDreamZero & \lbComplexDreamZero & \lbScoreDreamZero \\
Cosmos3-Edge-Policy~\citep{cosmos3} & WAM & \lbSizeCosmosEdge & \lbOpenCosmosEdge & \rlNoRLCosmosEdge & \lbSRCosmosEdge & \lbSimpleCosmosEdge & \lbModerateCosmosEdge & \lbComplexCosmosEdge & \lbScoreCosmosEdge \\
GR00T N1.6~\citep{bjorck2025gr00t} & VLA & \lbSizeGroot & \rlPubGrootOpen & \rlNoRLGroot & \rlPubGrootSR & \lbSimpleGroot & \lbModerateGroot & \lbComplexGroot & \rlPubGrootScoreLB \\
\midrule
Xiaomi-Robotics-1~\citep{xr1}$^\dagger$ & VLA & \sizeXrOne & -- & \cmark & \rlXrFairSR & \rlCatSimpleXrFair & \rlCatModerateXrFair & \rlCatComplexXrFair & \scXrFair \\
Cosmos3-Nano-Policy~\citep{cosmos3} & WAM & \lbSizeCosmosNano & \rlPubCosmosNanoOpen & \rlNoRLCosmosNano & \rlPubCosmosNanoSR & \lbSimpleCosmosNano & \lbModerateCosmosNano & \lbComplexCosmosNano & \rlPubCosmosNanoScoreLB \\
\rowcolor{black!6}
Ours (latent policy) & VLA$\to$WAM & \sizeOurs & -- & \cmark & \textbf{\pwNineteenThrSR} & \textbf{\pwTierSimple} & \textbf{\pwTierModerate} & \textbf{\pwTierComplex} & \textbf{\scOurs} \\
\bottomrule
\end{tabular}
\end{table*}

\paragraph{Training objective.}\label{sec:train}
Encoder and decoder are trained jointly from pretrained weights with the decoder's flow-matching objectives.
For a target $\mathbf{x}$ (the video latents of frames $1$--$T$, or actions $1$--$T$), noise level $\tau\in[0,1]$ and noise $\boldsymbol{\epsilon}\sim\mathcal{N}(0,\mathbf{I})$, the decoder outputs the velocity of $\mathbf{x}_\tau=(1-\tau)\mathbf{x}+\tau\boldsymbol{\epsilon}$:
\begin{equation}
\scalebox{0.90}{$\displaystyle\medmuskip=2mu\thickmuskip=3mu\relax \mathcal{L}=\lambda_v\|\mathbf{v}^{v}_\theta-(\boldsymbol{\epsilon}^{v}-\mathbf{x}^{v})\|^2+\lambda_a\|\mathbf{m}\odot(\mathbf{v}^{a}_\theta-(\boldsymbol{\epsilon}^{a}-\mathbf{x}^{a}))\|^2$},%
\label{eq:loss}
\end{equation}
where $\mathbf{v}^{v}_\theta$ and $\mathbf{v}^{a}_\theta$ are the decoder's output velocities for the video target $\mathbf{x}^{v}$ and the action target $\mathbf{x}^{a}$, both conditioned on $(\obs_0,\st_0,e,\enc(\obs_{0:T}))$, $\lambda_v$ and $\lambda_a$ weight the video and action losses equally, and $\mathbf{m}$ masks missing action channels.
To align the actions of different robots, we write them into one shared action layout: \implSharedDim{} shared channels hold the absolute end-effector pose, gripper opening and relative motion of up to two arms (single-arm robots use the right-arm slot), followed by each robot's native channels, zero-padded to \implMaxActionDim{} channels.
Human videos train the decoder through the video loss; EgoDex~\citep{hoque2025egodex} also supervises its tracked wrist-pose and pinch channels.

\subsection{Downstream applications}
\label{sec:apps}
Prior latent action models typically use their latents in one way. However, our encoder works on any videos, and our decoder executes latents on any embodiment, so the latent action space works well on many downstream applications.

\paragraph{Latent policies.}\label{sec:policy}
We train a policy model on the latent action space.
Using the trained encoder $\enc$ (\cref{sec:encdec}), we label every window of robotic data with a latent $\z_t=\enc(\obs_{t:t+T})$ and train a latent VLA $\pol$ to predict $\z_t$ from the instruction and past observations only:
\begin{equation}
\zhat_t=\pol\big(\obs_{t-h:t},\ \ell,\ \z_{t-T}\big),\qquad
\mathcal{L}_\pi=\big\|\zhat_t-\z_t\big\|^2,
\label{eq:policy}
\end{equation}
where $\obs_{t-h:t}$ are a few recent frames of observation images, $\ell$ is the instruction and $\z_{t-T}$ the latent of the previous window.
The policy never sees proprioception or actions, so everything embodiment-specific is left to the decoder.
At inference, the latent policy $\pol$ predicts $\zhat_t$ every $T$ steps, the frozen decoder turns it into a $T$-step action chunk from the current observation frame and state, and the actions are executed; the latent and the new observations are fed back to $\pol$ for predicting the next latent.

\paragraph{Multi-embodiment pretraining.}\label{sec:pretrain}
VLAs commonly handle heterogeneous robots with one action head per embodiment~\citep{octo2024,wang2024hpt,doshi2024crossformer}: each head regresses its robot's native actions, so each robot's data trains only its own head, and the heads' outputs differ in size and meaning.
We instead train a vision-language model as our latent policy model on many embodiments with a single shared latent head: data from every robot trains the same head to predict the latent, which describes motion in one space for all robots.
Predicting motion in this one space rather than each robot's own actions should make the policy less likely to overfit to a robot's action space and help it generalize to new tasks and scenes (\cref{sec:exp_pretrain}).
As a baseline, the same vision-language model is trained on identical windows with per-embodiment action heads regressing robots' native actions.

\paragraph{Cross-embodiment transfer.}\looseness=-1 \label{sec:human}
Because all embodiments share one latent action space in our encoder-decoder and $\enc$ reads only video, a clip of one embodiment can be decoded on another: across camera views, from robot to robot and from human to robot.
We slide a window of $T{+}1$ frames over any video, encode each window, and decode it with any robot's action interface, conditioned on the robot's \emph{live} camera frame and state; each decoded action chunk is executed before the next window is decoded.
No per-frame hand tracking, retargeting or human-robot correspondence is used during inference.

\section{Experiments}
\label{sec:exp}

\looseness=-1 We evaluate our encoder-decoder by its latent action representation (\cref{sec:exp_uniskill}) and cross-embodiment transfer (\cref{sec:exp_human}), and by its use in latent policies (\cref{sec:exp_robolab}) and multi-embodiment pretraining (\cref{sec:exp_pretrain}); \cref{sec:exp_shared} shows the shared latent action space.

\subsection{Experimental setup}
\IfFileExists{figs/fig_r2r_main.tex}{\begin{figure*}[t]
\centering
\includegraphics[width=\textwidth]{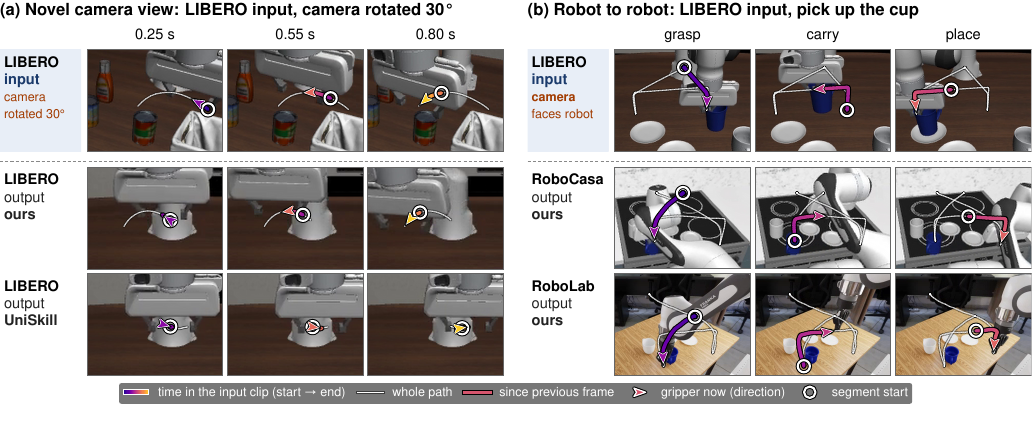}%
\caption{\textbf{New camera-view and robot-to-robot transfer.} (a)~A LIBERO clip filmed from a camera rotated by 30$^\circ$, decoded on LIBERO: our motion follows the input, while UniSkill's moves in the wrong direction and with a smaller magnitude. (b)~Ours: a LIBERO demonstration decoded on RoboCasa and RoboLab. White line: whole gripper path; colored line and arrowhead: path since the previous frame. LIBERO's camera faces the robot, while RoboCasa's and RoboLab's cameras are behind it, so left and right appear reversed.}
\label{fig:r2r}
\end{figure*}
}{}
\label{sec:exp_setup}
\paragraph{Implementation.}
Our decoder is adapted from the Cosmos3-Nano WAM~\citep{cosmos3}, and our encoder is adapted from a Qwen3-VL-8B~\citep{qwen3vl} vision-language model that maps each 17-frame clip to one latent token; both are trained jointly on \nDatasets{} datasets for \trainStepsFull{} steps on \nGPUs{} GPUs (details in \cref{sec:supp_impl}).
Latent policies are initialized from Xiaomi-Robotics-1~\citep{xr1} (Qwen3-VL-4B backbone), and the pretraining comparison uses a vanilla Qwen3-VL-4B.
Because we adapt the WAM to decode a given latent action rather than to predict the next actions, one denoising step is enough: on one A100, a control step of our latent policy takes \latStepOurs\,s for 16 actions (\latActOursMid\,ms per action), against \latStepCosmosExact\,s for 32 actions (\latActCosmos\,ms per action) for the Cosmos3 policy.

\setcounter{topnumber}{1}
\subsection{Latent policies}
\label{sec:exp_robolab}

\paragraph{Setup.}
\looseness=-1 We evaluate on RoboLab-120~\citep{robolab}, 120 simulated tabletop tasks for a DROID-style Franka, and report success rate (SR) and mean task progress (score).
\Cref{tab:robolab} compares our latent policy with published RoboLab-120 results and with two policies that each share a component with ours: NVIDIA's Cosmos3 policy (Cosmos3-Nano-Policy), fine-tuned from the same base WAM as our decoder to output actions, and Xiaomi-Robotics-1, which we fine-tune on DROID~\citep{khazatsky2024droid} from the same VLA weights as our latent policy.

\looseness=-1 Our design, which adapts the WAM as the decoder to learn a latent action space and then trains a latent policy in it, reaches \pwNineteenThrSR\% SR, outperforming the Cosmos3 policy (\rlPubCosmosNanoSR\%), Xiaomi-Robotics-1 (\rlXrFairSR\%) and the best open-source policy, FLUX 3 Action (\rlPubFluxSR\%), as well as OASIS WAM (\lbSROasis\%), which also combines a VLM with a WAM.
This suggests that our design is more effective than fine-tuning either the VLA or the WAM alone as the policy, and than connecting a VLM to a WAM through subtask planning.
We think this is because our latent policy and WAM decoder split the work: the policy predicts an embodiment-invariant next motion from the instruction and scene, and the decoder, which sees the live frame and state, turns it into precise actions. A latent action is also more concrete than a language subtask and more abstract than joint values (\cref{fig:paradigms}).

\looseness=-1 For a direct comparison, we train Xiaomi-Robotics-1 on the same DROID data and from the same weights as our latent policy, and our latent policy outperforms it by \rlGainXrPrinted{} points, which shows that latent actions are a better prediction target than native actions. Because the decoder is not used in policy training, both policies train a 5B model, so the gain comes from the latent action space rather than from a larger model.

\begin{table}[t]
\centering
\caption{\textbf{Multi-embodiment pretraining: one shared latent head vs.\ per-embodiment action heads.} Success rate (\%) with the same backbone and data (bottom: trained on DROID only). The shared latent head is better on every benchmark, most on RoboLab-120 and on the 7 RoboTwin tasks held out from training.}
\label{tab:xemb}
\footnotesize
\setlength{\tabcolsep}{2.1pt}
\begin{tabular}{@{}lcccc@{}}
\toprule
 & {\scriptsize Tasks} & {\scriptsize Per-embodiment} & {\scriptsize Shared latent} & \\[-1pt]
 & {\scriptsize $\times$ episodes} & {\scriptsize action heads} & {\scriptsize head (ours)} & {\scriptsize Difference} \\
\midrule
\multicolumn{5}{@{}l}{\emph{Trained on \xembDatasets{} robot datasets}}\\
RoboLab-120 & 120$\times$10 & \xembRoboLabPerhead & \textbf{\xembRoboLabLatent} & \xembRoboLabDelta \\
\multicolumn{5}{@{}l}{RoboCasa365}\\
\quad atomic & 18$\times$10 & \xembRoboCasaAtomicPerhead & \textbf{\xembRoboCasaAtomicLatent} & \xembRoboCasaAtomicDelta \\
\quad composite, seen & 16$\times$10 & \xembRoboCasaCompSeenPerhead & \textbf{\xembRoboCasaCompSeenLatent} & \xembRoboCasaCompSeenDelta \\
\quad composite, unseen & 16$\times$10 & \xembRoboCasaCompUnseenPerhead & \textbf{\xembRoboCasaCompUnseenLatent} & \xembRoboCasaCompUnseenDelta \\
\multicolumn{5}{@{}l}{RoboTwin}\\
\quad 43 trained tasks & 43$\times$10 & \xembRoboTwinPerhead & \textbf{\xembRoboTwinLatent} & \xembRoboTwinDelta \\
\quad 7 unseen tasks & 7$\times$10 & \xembRoboTwinZeroShotPerhead & \textbf{\xembRoboTwinZeroShotLatent} & \xembRoboTwinZeroShotDelta \\
LIBERO (4 suites) & 40$\times$50 & \xembLiberoPerhead & \textbf{\xembLiberoLatent} & \xembLiberoDelta \\
\midrule
\multicolumn{5}{@{}l}{\emph{Trained on DROID only, evaluated on RoboLab-120}}\\
\quad regression heads & 120$\times$10 & \rlXembDroPerheadSR & \textbf{\rlXembDroLatentSR} & \rlDeltaXembDroLatentPerhead \\
\quad flow-matching heads & 120$\times$10 & \rlXembDroFlowSR & \textbf{\rlXembDroLatentSR} & \rlDeltaXembDroLatentFlow \\
\bottomrule
\end{tabular}
\end{table}

\subsection{Multi-embodiment pretraining}
\label{sec:exp_pretrain}

\paragraph{Setup.}
To further test the latent action space as the output of policy models, we pretrain a vanilla Qwen3-VL-4B, a vision-language model rather than a VLA, on identical windows of \xembDatasets{} robot datasets with either one shared latent head or per-embodiment action heads (\cref{sec:pretrain}), and evaluate both by SR on RoboLab-120, LIBERO~\citep{liu2023libero}, RoboTwin~2.0~\citep{chen2025robotwin} and RoboCasa365~\citep{robocasa365}.
Neither the encoder-decoder nor the policies are trained on RoboLab, on 7 held-out RoboTwin tasks, or on RoboCasa365's unseen composite tasks.

The shared latent head is ahead on every benchmark (\cref{tab:xemb}), and its gain grows with the gap between the training and evaluation environments.
It is largest where the evaluation has new scenes or tasks: on RoboLab-120 (\xembRoboLabDelta{} points), whose simulated environment is absent from the policies' training data (a real-to-sim gap), and on the RoboTwin tasks held out from training (\xembRoboTwinZeroShotDelta); it is larger on RoboCasa365's unseen composite tasks than on its atomic ones (\xembRoboCasaCompUnseenDelta{} vs.\ \xembRoboCasaAtomicDelta), and smallest on LIBERO (\xembLiberoLatent\% vs.\ \xembLiberoPerhead\%), whose evaluation tasks and scenes are those of its training data and where both models are near the ceiling.
Trained on DROID only (bottom of \cref{tab:xemb}), the shared latent head also outperforms both regression and flow-matching action heads, so the gain is not due to a weak action head.

We attribute this to two properties of the latent action space.
It is unified: one latent action space for all robots prevents the policy from learning scene- or embodiment-specific mappings, so it is less likely to overfit to one robot's action space or scene layout.
It is semantic: the latents describe the motion rather than joint or pose states, so predicting them is less likely to hurt the generalization of the pretrained vision-language backbone.
The advantage of latent actions over native actions on one robot (\cref{sec:exp_robolab}) therefore carries over to more embodiments, and one shared head serves them all.

\begin{table}[t]
\centering
\caption{\textbf{Relative-action regression from frozen representations.} Normalized MSE on LARY~\citep{nie2026lary} (lower is better). We have the lowest error in every column.}
\label{tab:lary}
\footnotesize
\setlength{\tabcolsep}{2.0pt}
\begin{tabular}{@{}lcccccc@{}}
\toprule
 & \multicolumn{2}{c}{AgiBot} & \multicolumn{2}{c}{RoboCOIN} & CALVIN & VLABench \\
\cmidrule(lr){2-3}\cmidrule(lr){4-5}
Representation & seen & unseen & seen & unseen & & \\
\midrule
V-JEPA 2~\citep{assran2025vjepa2} & \lyAsJ & \lyAuJ & \lyRsJ & \lyRuJ & \lyCJ & \lyVJ \\
DINOv3~\citep{simeoni2025dinov3} & \lyAsD & \lyAuD & \lyRsD & \lyRuD & \lyCD & \lyVD \\
\midrule
LAPA~\citep{ye2024lapa} & \lyAsLa & \lyAuLa & \lyRsLa & \lyRuLa & \lyCLa & \lyVLa \\
LAPA-DINOv3~\citep{nie2026lary} & \lyAsLd & \lyAuLd & \lyRsLd & \lyRuLd & \lyCLd & \lyVLd \\
villa-X~\citep{chen2025villax} & \lyAsVx & \lyAuVx & \lyRsVx & \lyRuVx & \lyCVx & \lyVVx \\
UniVLA~\citep{bu2025univla} & \lyAsUv & \lyAuUv & \lyRsUv & \lyRuUv & \lyCUv & \lyVUv \\
UniSkill~\citep{kim2025uniskill} & \lyAsU & \lyAuU & \lyRsU & \lyRuU & \lyCU & \lyVU \\
\midrule
\rowcolor{black!6} Ours & \textbf{\lyAsO} & \textbf{\lyAuO} & \textbf{\lyRsO} & \textbf{\lyRuO} & \textbf{\lyCO} & \textbf{\lyVO} \\
\bottomrule
\end{tabular}
\end{table}

\subsection{Latent action representation}
\label{sec:exp_uniskill}

\paragraph{Setup.}
\looseness=-1 To test whether the latents capture the robot's motion, we use LARY~\citep{nie2026lary}, where a small MLP regresses a clip's action from each frozen representation (normalized MSE), but we regress relative actions instead of absolute ones, because a motion is a change in pose, not the pose itself.
We evaluate on AgiBot World~\citep{bu2025agibot} and RoboCOIN~\citep{wu2025robocoin} (in our training data, each with seen and held-out unseen tasks) and on CALVIN~\citep{mees2022calvin} and VLABench~\citep{zhang2024vlabench} (not in our training data). We compare with two self-supervised visual encoders, V-JEPA 2~\citep{assran2025vjepa2} and DINOv3~\citep{simeoni2025dinov3}, and with the latent action models LAPA~\citep{ye2024lapa}, LAPA-DINOv3~\citep{nie2026lary}, villa-X~\citep{chen2025villax}, UniVLA~\citep{bu2025univla} and UniSkill~\citep{kim2025uniskill}.

\looseness=-1 Our encoder has the lowest error on every dataset (\cref{tab:lary}), including CALVIN and VLABench, which are absent from our training data. This shows that our encoder generalizes to environments it was not trained on.
We attribute this to what each model encodes.
DINOv3 and V-JEPA 2 use 196 patch tokens per frame or frame pair to encode pixel detail.
Other latent action models learn their latents by predicting the next frame, in pixels (LAPA, villa-X, UniSkill) or in visual features (LAPA-DINOv3, UniVLA), so their latents also carry the scene's appearance changes, whereas ours is trained with a VLM encoder and a WAM decoder to reconstruct both the video and the actions on multiple embodiments.
With the WAM's prior world knowledge and this vision-action supervision, and because the decoder already sees the first frame and state, our single latent token encodes only the motion and represents relative actions better than all the baselines.

\subsection{Cross-embodiment transfer}
\label{sec:exp_human}

\paragraph{Setup.}
We decode held-out clips of four simulated robots on the same and on a different robot, clips of the unseen RT-1~\citep{brohan2023rt1} and CALVIN~\citep{mees2022calvin} datasets, LIBERO clips re-rendered from cameras rotated by 30$^\circ$ and 60$^\circ$, and our hand videos, and report the cosine similarity of the executed and source end-effector direction and orientation, and the gripper open/close agreement.
\Cref{tab:transfer} compares our transfer from video to actions with UniSkill's released skill extractor and skill-conditioned policies, which we train with its code on DROID (for RoboLab), LIBERO, RoboCasa365 and RoboTwin.

\paragraph{Same robot.}
\looseness=-1 On the same robot that recorded a clip, ours replays the robot actions much better on all four robots (direction \tqRtwDirOurs--\tqLibDirOurs{} vs.\ \tqRtwDirUs--\tqLibDirUs).
UniSkill follows these clips poorly on all four robots but does well on its training demonstrations on LIBERO (\mtOwnDirUs), which suggests that it overfits and does not generalize to unseen motions or scenes, whereas ours does.
We think this is because UniSkill first trains its encoder by reconstructing pixels and only then a decoder for each embodiment, whereas we train the encoder and decoder together on all embodiments and on both video and actions.

\IfFileExists{figs/fig4_h2r.tex}{\begin{figure}[!t]%
\centering
\includegraphics[width=0.55\linewidth]{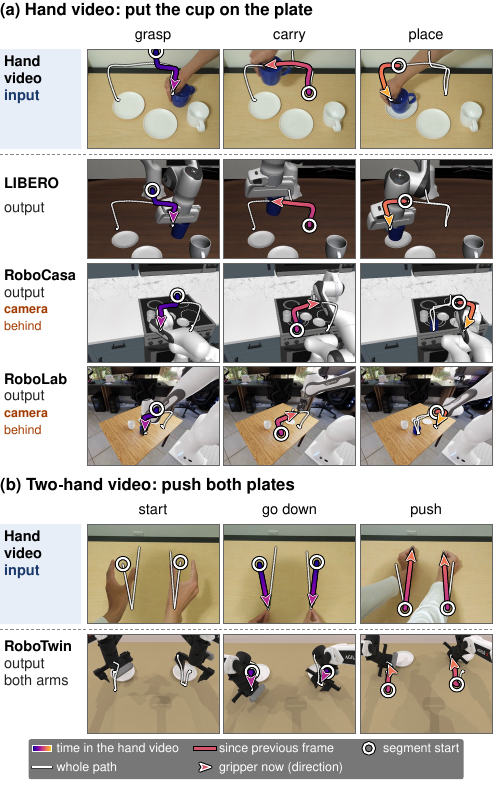}
\caption{\textbf{Human video to robot actions.} (a)~A hand video of putting a cup on a plate, decoded on three robots; LIBERO completes the task and the other two follow the motions. (b)~A two-hand plate push decoded on the bimanual RoboTwin. Lines as in \cref{fig:r2r}; the RoboCasa and RoboLab cameras look at the robot from behind, so left and right are reversed.}
\label{fig:human2robot}
\end{figure}
}{}
\begin{table}[t]
\centering
\caption{\looseness=-1 \textbf{Video-to-action transfer, UniSkill~\citep{kim2025uniskill} vs.\ ours.} All clips are held out except the training-data LIBERO clips, which test overfitting. Direction / orientation: cosine similarity of the source's and the executed end-effector motion / wrist rotation. Gripper: open/close agreement. RT-1 and CALVIN are unseen by our encoder-decoder. Ours is higher on every metric.}
\label{tab:transfer}
\footnotesize
\setlength{\tabcolsep}{1.9pt}%
\begin{tabular*}{0.62\linewidth}{@{}l@{\extracolsep{\fill}}cccccc@{}}%
\toprule
 & \multicolumn{2}{c}{Direction} & \multicolumn{2}{c}{Orientation} & \multicolumn{2}{c}{Gripper (\%)} \\
\cmidrule(lr){2-3}\cmidrule(lr){4-5}\cmidrule(lr){6-7}
 & UniSkill & Ours & UniSkill & Ours & UniSkill & Ours \\
\midrule
\multicolumn{7}{@{}l}{\emph{Same embodiment, demos from the training dataset}}\\
\quad LIBERO   & \mtOwnDirUs & \textbf{\mtOwnDirOurs} & \mtOwnOriUs & \textbf{\mtOwnOriOurs} & \mtOwnGripUs & \textbf{\mtOwnGripOurs} \\
\multicolumn{7}{@{}l}{\emph{Same embodiment}}\\
\quad RoboLab  & \tqRlDirUs & \textbf{\tqRlDirOurs} & \tqRlOriUs & \textbf{\tqRlOriOurs} & \tqRlGripUs & \textbf{\tqRlGripOurs} \\
\quad RoboCasa & \tqRcDirUs & \textbf{\tqRcDirOurs} & \tqRcOriUs & \textbf{\tqRcOriOurs} & \tqRcGripUs & \textbf{\tqRcGripOurs} \\
\quad RoboTwin & \tqRtwDirUs & \textbf{\tqRtwDirOurs} & \tqRtwOriUs & \textbf{\tqRtwOriOurs} & \tqRtwGripUs & \textbf{\tqRtwGripOurs} \\
\quad LIBERO   & \tqLibDirUs & \textbf{\tqLibDirOurs} & \tqLibOriUs & \textbf{\tqLibOriOurs} & \tqLibGripUs & \textbf{\tqLibGripOurs} \\
\multicolumn{7}{@{}l}{\emph{Same embodiment, rotated camera view}}\\
\quad 30$^\circ$ & \tqCamThirtyDirUs & \textbf{\tqCamThirtyDirOurs} & \tqCamThirtyOriUs & \textbf{\tqCamThirtyOriOurs} & \tqCamThirtyGripUs & \textbf{\tqCamThirtyGripOurs} \\
\quad 60$^\circ$ & \tqCamSixtyDirUs & \textbf{\tqCamSixtyDirOurs} & \tqCamSixtyOriUs & \textbf{\tqCamSixtyOriOurs} & \tqCamSixtyGripUs & \textbf{\tqCamSixtyGripOurs} \\
\midrule
\multicolumn{7}{@{}l}{\emph{Different embodiment (seen: the robots above)}}\\
\quad Seen $\to$ seen & \tqRtrDirUs & \textbf{\tqRtrDirOurs} & \tqRtrOriUs & \textbf{\tqRtrOriOurs} & \tqRtrGripUs & \textbf{\tqRtrGripOurs} \\
\quad RT-1 $\to$ seen & \nsRtUsDir & \textbf{\nsRtOursDir} & \nsRtUsOri & \textbf{\nsRtOursOri} & \nsRtUsGrip & \textbf{\nsRtOursGrip} \\
\quad CALVIN $\to$ seen & \nsCalUsDir & \textbf{\nsCalOursDirTab} & \nsCalUsOri & \textbf{\nsCalOursOri} & \nsCalUsGrip & \textbf{\nsCalOursGrip} \\
\bottomrule
\end{tabular*}
\end{table}

\paragraph{New camera view.}
\Cref{tab:transfer} and \cref{fig:r2r}a also show that our encoder-decoder generalizes to new camera views: with the input camera rotated by 30$^\circ$, our decoded motion follows the source's direction far better than UniSkill's (\tqCamThirtyDirOurs{} vs.\ \tqCamThirtyDirUs), and at 60$^\circ$ we still follow the source better (\tqCamSixtyDirOurs{} vs.\ \tqCamSixtyDirUs).
We use no viewpoint augmentation during training, so the rotated views are new to the model.
The transfer comes from the latents encoding the motion itself rather than an overfit mapping from pixels to robot states, which would not generalize to new camera views.
A demonstration therefore does not have to be filmed from the robot's own camera view, which makes demonstrations easier to collect.

\paragraph{Robot to robot.}
\looseness=-1 The latent action space also transfers between robot types: \cref{tab:transfer} shows that our decoded motion still follows the source's direction on another robot (\tqRtrDirOurs, pooled over all pairs of the four robots), whereas UniSkill's hardly does (\tqRtrDirUs).
The latent action space also transfers from embodiments and environments that our encoder-decoder never saw. Clips of RT-1's~\citep{brohan2023rt1} Google Robot, an embodiment absent from our training data, transfer to our robots as well as clips of our training robots do (direction \nsRtOursDir), and so do clips from the unseen CALVIN~\citep{mees2022calvin} simulator (\nsCalOursDirTab). This suggests that our encoder-decoder can work on video clips from new embodiments.
On demonstrations (\cref{fig:r2r}b), the output robot follows the input robot's demonstration faithfully, even when the two cameras face opposite ways (LIBERO's camera is in front of the robot, RoboCasa's and RoboLab's behind it): the actions transfer with a consistent sense of where the robot is facing, defining left and right by the robot rather than by the camera.
This transfer across robots and opposite camera views shows that the latent captures general motions rather than movements overfit to one robot and camera.

\paragraph{Human to robot.}
We can also transfer human hand videos to robot motion without hand tracking or retargeting (\cref{fig:human2robot}).
This works because human video trains the same latent action space through the video loss, and EgoDex's wrist-pose and pinch channels use the robots' action layout, so a hand and a gripper map to the same latent space.
We recorded our hand videos at home, with scenes, hands and cameras unlike those of the human videos used to train our encoder-decoder.
In the one-hand example (\cref{fig:human2robot}a), LIBERO, whose camera viewpoint and table layout are close to our recording setup, successfully completes the task: it picks up the cup and places it on the plate.
RoboCasa and RoboLab follow the hand's motion but miss the cup, as their scenes are laid out differently.
In the bimanual example (\cref{fig:human2robot}b), our video shows no plates, yet RoboTwin's arms still push both plates forward by following our hand movements.
These examples demonstrate that a robot's motion can be controlled easily from hand videos filmed anywhere by any camera, even of an empty scene with only our hands.

\subsection{Shared latent action space}
\label{sec:exp_shared}
\Cref{fig:latentmap} gives further evidence that the latents of different embodiments share one space of motions.
It shows a UMAP of the latents of seven motions (left, right, up, down, open, close and holding still) from four robots and human videos.
Clips of the same motion from different embodiments lie together: a clip's five nearest latents from other embodiments share its motion in \lmNNCross\% of cases (\lmNNWithin\% from its embodiment).
This emerges without any loss aligning embodiments. We hypothesize that this alignment arises from training a shared latent space to reconstruct robot actions and human videos.

\IfFileExists{figs/fig_latent_map.tex}{\begin{figure}[!t]%
\centering
\includegraphics[width=0.6\linewidth]{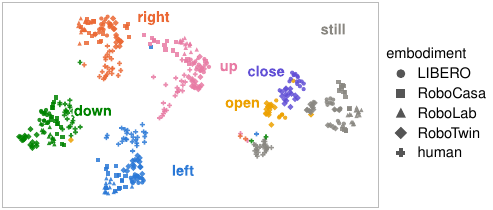}
\caption{\textbf{The latent action space.} UMAP~\citep{mcinnes2018umap} of the latents from four robots and human videos (EgoDex~\citep{hoque2025egodex} and our recordings). The same motion from different embodiments lies together.}
\label{fig:latentmap}
\end{figure}
}{}

\section{Conclusion}
\label{sec:conclusion}

We presented a latent action space learned with a vision-language model as its encoder and a world action model as its decoder; training it on video and the actions of many embodiments works better than vision supervision alone or per-embodiment action supervision.
Latent policies trained in this space achieve strong results on RoboLab-120 and scale up to multi-embodiment pretraining with one shared head. The latent actions transfer across camera views and embodiments, from robot to robot and from human to robot.
Anything that produces latents can therefore act on every robot the decoder knows: a latent policy, a human demonstration, or potentially a video from a text-to-video model.
This suggests a new way to train robot policies: first learn a unified latent action space, then train policies in it, and let the decoder turn their latents into actions.

\section*{LLM Usage Statement}
We used LLM-based tools from OpenAI (ChatGPT) and Anthropic (Claude) in this work. We gave the manuscript to these models to obtain reviewer-style feedback. Agentic coding assistants carried out multi-step implementation tasks with limited step-by-step direction, and tools generated drafts of figures and diagrams that the authors reviewed, edited and approved. For the writing, related work and citations, experiment design and analysis, data preparation, and research ideas, tools only assisted by editing or refining author-produced content. The authors take full responsibility for all submitted content and reviewed and verified all AI-assisted text, code, figures and results.

\makeatletter\renewcommand{\bibsection}{\section*{\refname}}\makeatother%
{
    \small
    \bibliographystyle{plainnat}
    \bibliography{main,suppl}

\begin{thebibliography}{79}
\providecommand{\natexlab}[1]{#1}
\providecommand{\url}[1]{\texttt{#1}}
\expandafter\ifx\csname urlstyle\endcsname\relax
  \providecommand{\doi}[1]{doi: #1}\else
  \providecommand{\doi}{doi: \begingroup \urlstyle{rm}\Url}\fi

\bibitem[{AgiBot World Contributors} et~al.(2025){AgiBot World Contributors},
  Bu, Cai, Chen, Cui, Ding, Feng, Gao, He, Hu, et~al.]{bu2025agibot}
{AgiBot World Contributors}, Qingwen Bu, Jisong Cai, Li~Chen, Xiuqi Cui, Yan
  Ding, Siyuan Feng, Shenyuan Gao, Xindong He, Xuan Hu, et~al.
\newblock {AgiBot World Colosseo: A Large-scale Manipulation Platform for
  Scalable and Intelligent Embodied Systems}.
\newblock In \emph{IEEE/RSJ International Conference on Intelligent Robots and
  Systems (IROS)}, 2025.

\bibitem[Alvarez et~al.(2026)Alvarez, Caballero, Matsushima, Iwasawa, and
  Matsuo]{alvarez2026similarity}
Maxime Alvarez, Renzo Caballero, Tatsuya Matsushima, Yusuke Iwasawa, and Yutaka
  Matsuo.
\newblock {Improving Cross-embodiment Transfer in Latent Action Models with
  {Action-Similarity} Supervision}.
\newblock \emph{arXiv preprint arXiv:2609.19846}, 2026.

\bibitem[Assran et~al.(2025)Assran, Bardes, Fan, Garrido, Howes, Komeili,
  Muckley, Rizvi, Roberts, Sinha, Zholus, Arnaud, Gejji, Martin, Hogan, Dugas,
  Bojanowski, Khalidov, Labatut, Massa, Szafraniec, Krishnakumar, Li, Ma,
  Chandar, Meier, LeCun, Rabbat, and Ballas]{assran2025vjepa2}
Mido Assran, Adrien Bardes, David Fan, Quentin Garrido, Russell Howes, Mojtaba
  Komeili, Matthew Muckley, Ammar Rizvi, Claire Roberts, Koustuv Sinha, Artem
  Zholus, Sergio Arnaud, Abha Gejji, Ada Martin, Francois~Robert Hogan, Daniel
  Dugas, Piotr Bojanowski, Vasil Khalidov, Patrick Labatut, Francisco Massa,
  Marc Szafraniec, Kapil Krishnakumar, Yong Li, Xiaodong Ma, Sarath Chandar,
  Franziska Meier, Yann LeCun, Michael Rabbat, and Nicolas Ballas.
\newblock {V-JEPA 2: Self-Supervised Video Models Enable Understanding,
  Prediction and Planning}.
\newblock \emph{arXiv preprint arXiv:2506.09985}, 2025.

\bibitem[Bai et~al.(2025)Bai, Cai, Chen, Chen, Chen, Cheng, Deng, Ding, Gao,
  Ge, et~al.]{qwen3vl}
Shuai Bai, Yuxuan Cai, Ruizhe Chen, Keqin Chen, Xionghui Chen, Zesen Cheng,
  Lianghao Deng, Wei Ding, Chang Gao, Chunjiang Ge, et~al.
\newblock {Qwen3-VL Technical Report}.
\newblock \emph{arXiv preprint arXiv:2511.21631}, 2025.

\bibitem[Bharadhwaj et~al.(2025)Bharadhwaj, Dwibedi, Gupta, Tulsiani, Doersch,
  Xiao, Shah, Xia, Sadigh, and Kirmani]{bharadhwaj2025gen2act}
Homanga Bharadhwaj, Debidatta Dwibedi, Abhinav Gupta, Shubham Tulsiani, Carl
  Doersch, Ted Xiao, Dhruv Shah, Fei Xia, Dorsa Sadigh, and Sean Kirmani.
\newblock {Gen2Act: Human Video Generation in Novel Scenarios enables
  Generalizable Robot Manipulation}.
\newblock In \emph{Conference on Robot Learning (CoRL)}, 2025.

\bibitem[Bi et~al.(2025)Bi, Tan, Xie, Wang, Huang, Liu, Zhao, Feng, Xiang,
  Rong, et~al.]{bi2025motus}
Hongzhe Bi, Hengkai Tan, Shenghao Xie, Zeyuan Wang, Shuhe Huang, Haitian Liu,
  Ruowen Zhao, Yao Feng, Chendong Xiang, Yinze Rong, et~al.
\newblock {Motus: A Unified Latent Action World Model}.
\newblock \emph{arXiv preprint arXiv:2512.13030}, 2025.

\bibitem[Black et~al.(2025)Black, Brown, Driess, Esmail, Equi, Finn, Fusai,
  Groom, Hausman, Ichter, et~al.]{black2024pi0}
Kevin Black, Noah Brown, Danny Driess, Adnan Esmail, Michael Equi, Chelsea
  Finn, Niccolo Fusai, Lachy Groom, Karol Hausman, Brian Ichter, et~al.
\newblock {$\pi_0$: A Vision-Language-Action Flow Model for General Robot
  Control}.
\newblock In \emph{Robotics: Science and Systems (RSS)}, 2025.

\bibitem[{Black Forest Labs}(2026)]{bfl2026flux3action}
{Black Forest Labs}.
\newblock {{FLUX 3 Action}: A 7{B} World Action Model for Robot Control}.
\newblock \url{https://bfl.ai/models/flux-3-action}, 2026.

\bibitem[Brohan et~al.(2023)Brohan, Brown, Carbajal, Chebotar, Dabis, Finn,
  Gopalakrishnan, Hausman, Herzog, Hsu, et~al.]{brohan2023rt1}
Anthony Brohan, Noah Brown, Justice Carbajal, Yevgen Chebotar, Joseph Dabis,
  Chelsea Finn, Keerthana Gopalakrishnan, Karol Hausman, Alex Herzog, Jasmine
  Hsu, et~al.
\newblock {RT-1: Robotics Transformer for Real-World Control at Scale}.
\newblock In \emph{Robotics: Science and Systems (RSS)}, 2023.

\bibitem[Bruce et~al.(2024)Bruce, Dennis, Edwards, Parker-Holder, Shi, Hughes,
  Lai, Mavalankar, Steigerwald, Apps, et~al.]{bruce2024genie}
Jake Bruce, Michael Dennis, Ashley Edwards, Jack Parker-Holder, Yuge Shi,
  Edward Hughes, Matthew Lai, Aditi Mavalankar, Richie Steigerwald, Chris Apps,
  et~al.
\newblock {Genie: Generative Interactive Environments}.
\newblock In \emph{International Conference on Machine Learning (ICML)}, 2024.

\bibitem[Bu et~al.(2025)Bu, Yang, Cai, Gao, Ren, Yao, Luo, and
  Li]{bu2025univla}
Qingwen Bu, Yanting Yang, Jisong Cai, Shenyuan Gao, Guanghui Ren, Maoqing Yao,
  Ping Luo, and Hongyang Li.
\newblock {UniVLA: Learning to Act Anywhere with Task-centric Latent Actions}.
\newblock In \emph{Robotics: Science and Systems (RSS)}, 2025.

\bibitem[Chen et~al.(2026)Chen, Wang, Cui, Zhou, Shao, Li, Su, Gan, Wang, Fu,
  Yang, and Yue]{chen2026host}
Guangyan Chen, Meiling Wang, Te~Cui, Zichen Zhou, Qi~Shao, Shalfun Li, Hang Su,
  Roy Gan, Hao Wang, Mengyin Fu, Yi~Yang, and Yufeng Yue.
\newblock {HOST: Robots Acquire Manipulation Skills in Seconds from a Single
  Human Video}.
\newblock \emph{arXiv preprint arXiv:2607.20033}, 2026.

\bibitem[Chen et~al.(2025{\natexlab{a}})Chen, Chen, Chen, Cai, Liu, Li, Liang,
  Lin, Ge, Gu, et~al.]{chen2025robotwin}
Tianxing Chen, Zanxin Chen, Baijun Chen, Zijian Cai, Yibin Liu, Zixuan Li,
  Qiwei Liang, Xianliang Lin, Yiheng Ge, Zhenyu Gu, et~al.
\newblock {RoboTwin 2.0: A Scalable Data Generator and Benchmark with Strong
  Domain Randomization for Robust Bimanual Robotic Manipulation}.
\newblock \emph{arXiv preprint arXiv:2506.18088}, 2025{\natexlab{a}}.

\bibitem[Chen et~al.(2024)Chen, Guo, He, Zhang, Zhang, Yang, Zhao, and
  Bian]{chen2024igor}
Xiaoyu Chen, Junliang Guo, Tianyu He, Chuheng Zhang, Pushi Zhang, Derek~Cathera
  Yang, Li~Zhao, and Jiang Bian.
\newblock {IGOR: Image-GOal Representations are the Atomic Control Units for
  Foundation Models in Embodied AI}.
\newblock \emph{arXiv preprint arXiv:2411.00785}, 2024.

\bibitem[Chen et~al.(2025{\natexlab{b}})Chen, Wei, Zhang, Zhang, Wang, Guo,
  Yang, Wang, Xiao, Zhao, Chen, and Bian]{chen2025villax}
Xiaoyu Chen, Hangxing Wei, Pushi Zhang, Chuheng Zhang, Kaixin Wang, Yanjiang
  Guo, Rushuai Yang, Yucen Wang, Xinquan Xiao, Li~Zhao, Jianyu Chen, and Jiang
  Bian.
\newblock {villa-X: Enhancing Latent Action Modeling in Vision-Language-Action
  Models}.
\newblock \emph{arXiv preprint arXiv:2507.23682}, 2025{\natexlab{b}}.

\bibitem[Chen et~al.(2025{\natexlab{c}})Chen, Ge, Tang, Li, Ge, Ding, Shan, and
  Liu]{chen2025moto}
Yi~Chen, Yuying Ge, Weiliang Tang, Yizhuo Li, Yixiao Ge, Mingyu Ding, Ying
  Shan, and Xihui Liu.
\newblock {Moto: Latent Motion Token as the Bridging Language for Learning
  Robot Manipulation from Videos}.
\newblock In \emph{IEEE/CVF International Conference on Computer Vision
  (ICCV)}, 2025{\natexlab{c}}.

\bibitem[Doshi et~al.(2024)Doshi, Walke, Mees, Dasari, and
  Levine]{doshi2024crossformer}
Ria Doshi, Homer Walke, Oier Mees, Sudeep Dasari, and Sergey Levine.
\newblock {Scaling Cross-Embodied Learning: One Policy for Manipulation,
  Navigation, Locomotion and Aviation}.
\newblock In \emph{Conference on Robot Learning (CoRL)}, 2024.

\bibitem[Du et~al.(2023)Du, Yang, Dai, Dai, Nachum, Tenenbaum, Schuurmans, and
  Abbeel]{du2023unipi}
Yilun Du, Mengjiao Yang, Bo~Dai, Hanjun Dai, Ofir Nachum, Joshua~B. Tenenbaum,
  Dale Schuurmans, and Pieter Abbeel.
\newblock {Learning Universal Policies via Text-Guided Video Generation}.
\newblock In \emph{Advances in Neural Information Processing Systems
  (NeurIPS)}, 2023.

\bibitem[Fan et~al.(2026)Fan, Wu, Che, Wang, Wu, Liao, Liu, Zhang, Zhao, Xu,
  Li, Liu, Zhang, Wan, and Tang]{fan2026xr1}
Shichao Fan, Kun Wu, Zhengping Che, Xinhua Wang, Di~Wu, Fei Liao, Ning Liu,
  Yixue Zhang, Zhen Zhao, Zhiyuan Xu, Meng Li, Qingjie Liu, Shanghang Zhang,
  Min Wan, and Jian Tang.
\newblock {{XR-1}: Towards Versatile {Vision-Language-Action} Models via
  Learning Unified {Vision-Motion} Representations}.
\newblock In \emph{International Conference on Machine Learning (ICML)}, 2026.
\newblock arXiv:2511.02776.

\bibitem[Gao et~al.(2025)Gao, Zhou, Du, Zhang, and Gan]{gao2025adaworld}
Shenyuan Gao, Siyuan Zhou, Yilun Du, Jun Zhang, and Chuang Gan.
\newblock {{AdaWorld}: Learning Adaptable World Models with Latent Actions}.
\newblock In \emph{International Conference on Machine Learning (ICML)}, 2025.

\bibitem[Gao et~al.(2026)Gao, Liang, Zheng, Malik, Ye, Yu, Tseng, Dong, Mo,
  Lin, Ma, Nah, Magne, Xiang, Xie, Zheng, Niu, Tan, Zentner, Kurian, Indupuru,
  Jannaty, Gu, Zhang, Malik, Abbeel, Liu, Zhu, Jang, and Fan]{gao2026dreamdojo}
Shenyuan Gao, William Liang, Kaiyuan Zheng, Ayaan Malik, Seonghyeon Ye, Sihyun
  Yu, Wei-Cheng Tseng, Yuzhu Dong, Kaichun Mo, Chen-Hsuan Lin, Qianli Ma,
  Seungjun Nah, Loic Magne, Jiannan Xiang, Yuqi Xie, Ruijie Zheng, Dantong Niu,
  You~Liang Tan, K.~R. Zentner, George Kurian, Suneel Indupuru, Pooya Jannaty,
  Jinwei Gu, Jun Zhang, Jitendra Malik, Pieter Abbeel, Ming-Yu Liu, Yuke Zhu,
  Joel Jang, and Linxi Fan.
\newblock {{DreamDojo}: A Generalist Robot World Model from {Large-Scale} Human
  Videos}.
\newblock \emph{arXiv preprint arXiv:2602.06949}, 2026.

\bibitem[Hoque et~al.(2026)Hoque, Huang, Yoon, Sivapurapu, and
  Zhang]{hoque2025egodex}
Ryan Hoque, Peide Huang, David~J. Yoon, Mouli Sivapurapu, and Jian Zhang.
\newblock {EgoDex: Learning Dexterous Manipulation from Large-Scale Egocentric
  Video}.
\newblock In \emph{International Conference on Learning Representations
  (ICLR)}, 2026.

\bibitem[Hu et~al.(2022)Hu, Shen, Wallis, Allen-Zhu, Li, Wang, Wang, and
  Chen]{hu2022lora}
Edward~J. Hu, Yelong Shen, Phillip Wallis, Zeyuan Allen-Zhu, Yuanzhi Li, Shean
  Wang, Lu~Wang, and Weizhu Chen.
\newblock {LoRA: Low-Rank Adaptation of Large Language Models}.
\newblock In \emph{International Conference on Learning Representations
  (ICLR)}, 2022.

\bibitem[Jain et~al.(2024)Jain, Attarian, Joshi, Wahid, Driess, Vuong, Sanketi,
  Sermanet, Welker, Chan, Gilitschenski, Bisk, and Dwibedi]{jain2024vid2robot}
Vidhi Jain, Maria Attarian, Nikhil~J Joshi, Ayzaan Wahid, Danny Driess, Quan
  Vuong, Pannag~R Sanketi, Pierre Sermanet, Stefan Welker, Christine Chan, Igor
  Gilitschenski, Yonatan Bisk, and Debidatta Dwibedi.
\newblock {Vid2Robot: End-to-end Video-conditioned Policy Learning with
  Cross-Attention Transformers}.
\newblock In \emph{Robotics: Science and Systems (RSS)}, 2024.

\bibitem[Kareer et~al.(2025)Kareer, Patel, Punamiya, Mathur, Cheng, Wang,
  Hoffman, and Xu]{kareer2025egomimic}
Simar Kareer, Dhruv Patel, Ryan Punamiya, Pranay Mathur, Shuo Cheng, Chen Wang,
  Judy Hoffman, and Danfei Xu.
\newblock {EgoMimic: Scaling Imitation Learning via Egocentric Video}.
\newblock In \emph{IEEE International Conference on Robotics and Automation
  (ICRA)}, 2025.

\bibitem[Khazatsky et~al.(2024)Khazatsky, Pertsch, Nair, Balakrishna, Dasari,
  Karamcheti, Nasiriany, Srirama, Chen, Ellis, et~al.]{khazatsky2024droid}
Alexander Khazatsky, Karl Pertsch, Suraj Nair, Ashwin Balakrishna, Sudeep
  Dasari, Siddharth Karamcheti, Soroush Nasiriany, Mohan~Kumar Srirama,
  Lawrence~Yunliang Chen, Kirsty Ellis, et~al.
\newblock {DROID: A Large-Scale In-The-Wild Robot Manipulation Dataset}.
\newblock In \emph{Robotics: Science and Systems (RSS)}, 2024.

\bibitem[Kim et~al.(2025)Kim, Kang, Kang, Cho, Kim, and Lee]{kim2025uniskill}
Hanjung Kim, Jaehyun Kang, Hyolim Kang, Meedeum Cho, Seon~Joo Kim, and
  Youngwoon Lee.
\newblock {UniSkill: Imitating Human Videos via Cross-Embodiment Skill
  Representations}.
\newblock In \emph{Conference on Robot Learning (CoRL)}, 2025.

\bibitem[Kim et~al.(2024)Kim, Pertsch, et~al.]{kim2024openvla}
Moo~Jin Kim, Karl Pertsch, et~al.
\newblock {{OpenVLA}: An Open-Source Vision-Language-Action Model}.
\newblock In \emph{Conference on Robot Learning (CoRL)}, 2024.

\bibitem[Kim et~al.(2026)Kim, Gao, Lin, Lin, Ge, Lam, Liang, Song, Liu, Finn,
  and Gu]{kim2026cosmospolicy}
Moo~Jin Kim, Yihuai Gao, Tsung-Yi Lin, Yen-Chen Lin, Yunhao Ge, Grace Lam,
  Percy Liang, Shuran Song, Ming-Yu Liu, Chelsea Finn, and Jinwei Gu.
\newblock {Cosmos Policy: Fine-Tuning Video Models for Visuomotor Control and
  Planning}.
\newblock \emph{arXiv preprint arXiv:2601.16163}, 2026.

\bibitem[Lepert et~al.(2025)Lepert, Fang, and Bohg]{lepert2025phantom}
Marion Lepert, Jiaying Fang, and Jeannette Bohg.
\newblock {Phantom: Training Robots Without Robots Using Only Human Videos}.
\newblock In \emph{Conference on Robot Learning (CoRL)}, 2025.

\bibitem[Li et~al.(2025)Li, Gao, Sadigh, and Song]{li2025uva}
Shuang Li, Yihuai Gao, Dorsa Sadigh, and Shuran Song.
\newblock {Unified Video Action Model}.
\newblock In \emph{Robotics: Science and Systems (RSS)}, 2025.

\bibitem[Li et~al.(2026)Li, Zheng, Gu, Ma, Yu, Zheng, Nie, Yuan, Zang, Li,
  Tian, Liu, Zhang, and Ding]{li2026intention}
Xiang Li, Yupeng Zheng, Songen Gu, Huailiang Ma, Feng Yu, Yuhang Zheng, Xian
  Nie, Shanshuai Yuan, Yujie Zang, Weize Li, Shuai Tian, Moyang Liu, Ya-Qin
  Zhang, and Wenchao Ding.
\newblock {Latent Action as Intention Enables Efficient Future Imagination for
  World Action Models}.
\newblock \emph{arXiv preprint arXiv:2608.24882}, 2026.

\bibitem[Li et~al.(2024)Li, Hsu, Gu, Pertsch, Mees, Walke, Fu, Lunawat, Sieh,
  Kirmani, Levine, Wu, Finn, Su, Vuong, and Xiao]{li2024simplerenv}
Xuanlin Li, Kyle Hsu, Jiayuan Gu, Karl Pertsch, Oier Mees, Homer~Rich Walke,
  Chuyuan Fu, Ishikaa Lunawat, Isabel Sieh, Sean Kirmani, Sergey Levine, Jiajun
  Wu, Chelsea Finn, Hao Su, Quan Vuong, and Ted Xiao.
\newblock {Evaluating Real-World Robot Manipulation Policies in Simulation}.
\newblock \emph{arXiv preprint arXiv:2405.05941}, 2024.

\bibitem[Liang et~al.(2026)Liang, Czempin, Hong, Zhou, Wang, Biyik, and
  Tu]{liang2025clam}
Anthony Liang, Pavel Czempin, Matthew~M. Hong, Yutai Zhou, Jingzhen Wang, Erdem
  Biyik, and Stephen Tu.
\newblock {CLAM: Continuous Latent Action Models for Robot Learning from
  Unlabeled Demonstrations}.
\newblock In \emph{IEEE/RSJ International Conference on Intelligent Robots and
  Systems (IROS)}, 2026.

\bibitem[Liao et~al.(2025)Liao, Zhou, Huang, Yang, Chen, Jiang, Hu, Cai, Liu,
  Luo, et~al.]{liao2025genieenvisioner}
Yue Liao, Pengfei Zhou, Siyuan Huang, Donglin Yang, Shengcong Chen, Yuxin
  Jiang, Yue Hu, Jingbin Cai, Si~Liu, Jianlan Luo, et~al.
\newblock {Genie Envisioner: A Unified World Foundation Platform for Robotic
  Manipulation}.
\newblock \emph{arXiv preprint arXiv:2508.05635}, 2025.

\bibitem[Lipman et~al.(2023)Lipman, Chen, Ben-Hamu, Nickel, and
  Le]{lipman2023flow}
Yaron Lipman, Ricky T.~Q. Chen, Heli Ben-Hamu, Maximilian Nickel, and Matt Le.
\newblock {Flow Matching for Generative Modeling}.
\newblock In \emph{International Conference on Learning Representations
  (ICLR)}, 2023.

\bibitem[Liu et~al.(2023{\natexlab{a}})Liu, Zhu, Gao, Feng, Liu, Zhu, and
  Stone]{liu2023libero}
Bo~Liu, Yifeng Zhu, Chongkai Gao, Yihao Feng, Qiang Liu, Yuke Zhu, and Peter
  Stone.
\newblock {LIBERO: Benchmarking Knowledge Transfer for Lifelong Robot
  Learning}.
\newblock In \emph{Advances in Neural Information Processing Systems
  (NeurIPS)}, 2023{\natexlab{a}}.

\bibitem[Liu et~al.(2025)Liu, Wu, Li, Tan, Chen, Wang, Xu, Su, and
  Zhu]{liu2024rdt}
Songming Liu, Lingxuan Wu, Bangguo Li, Hengkai Tan, Huayu Chen, Zhengyi Wang,
  Ke~Xu, Hang Su, and Jun Zhu.
\newblock {RDT-1B: a Diffusion Foundation Model for Bimanual Manipulation}.
\newblock In \emph{International Conference on Learning Representations
  (ICLR)}, 2025.

\bibitem[Liu et~al.(2023{\natexlab{b}})Liu, Gong, and Liu]{liu2023flow}
Xingchao Liu, Chengyue Gong, and Qiang Liu.
\newblock {Flow Straight and Fast: Learning to Generate and Transfer Data with
  Rectified Flow}.
\newblock In \emph{International Conference on Learning Representations
  (ICLR)}, 2023{\natexlab{b}}.

\bibitem[Lv et~al.(2026)Lv, Lin, Jiang, Wang, Deng, and Shou]{lv2026skeleton}
Qi~Lv, Jiayi Lin, Yuxin Jiang, Jianzong Wang, Xiang Deng, and Mike~Zheng Shou.
\newblock {{Skeleton-Grounded} Latent Action Model for Robot World Models}.
\newblock \emph{arXiv preprint arXiv:2610.31474}, 2026.

\bibitem[McInnes et~al.(2018)McInnes, Healy, and Melville]{mcinnes2018umap}
Leland McInnes, John Healy, and James Melville.
\newblock {{UMAP}: Uniform Manifold Approximation and Projection for Dimension
  Reduction}.
\newblock \emph{arXiv preprint arXiv:1802.03426}, 2018.

\bibitem[Mees et~al.(2022)Mees, Hermann, Rosete-Beas, and
  Burgard]{mees2022calvin}
Oier Mees, Lukas Hermann, Erick Rosete-Beas, and Wolfram Burgard.
\newblock {CALVIN: A Benchmark for Language-Conditioned Policy Learning for
  Long-Horizon Robot Manipulation Tasks}.
\newblock \emph{IEEE Robotics and Automation Letters (RA-L)}, 2022.

\bibitem[Nasiriany et~al.(2026)Nasiriany, Nasiriany, Maddukuri, and
  Zhu]{robocasa365}
Soroush Nasiriany, Sepehr Nasiriany, Abhiram Maddukuri, and Yuke Zhu.
\newblock {RoboCasa365: A Large-Scale Simulation Framework for Training and
  Benchmarking Generalist Robots}.
\newblock In \emph{International Conference on Learning Representations
  (ICLR)}, 2026.

\bibitem[Nie et~al.(2026)Nie, Chen, Lv, Kuang, Li, Cao, and Cai]{nie2026lary}
Dujun Nie, Fengjiao Chen, Qi~Lv, Jun Kuang, Xiaoyu Li, Xuezhi Cao, and Xunliang
  Cai.
\newblock {{LARY}: A Latent Action Representation Yielding Benchmark for
  Generalizable {Vision-to-Action} Alignment}.
\newblock \emph{arXiv preprint arXiv:2604.11689}, 2026.

\bibitem[Nikulin et~al.(2025)Nikulin, Zisman, Tarasov, Lyubaykin, Polubarov,
  Kiselev, and Kurenkov]{nikulin2025supervision}
Alexander Nikulin, Ilya Zisman, Denis Tarasov, Nikita Lyubaykin, Andrei
  Polubarov, Igor Kiselev, and Vladislav Kurenkov.
\newblock {Latent Action Learning Requires Supervision in the Presence of
  Distractors}.
\newblock In \emph{International Conference on Machine Learning (ICML)}, 2025.

\bibitem[{NVIDIA}(2026)]{cosmos3}
{NVIDIA}.
\newblock {Cosmos 3: Omnimodal World Models for Physical AI}.
\newblock \emph{arXiv preprint arXiv:2606.02800}, 2026.

\bibitem[{NVIDIA} et~al.(2025){NVIDIA}, Bjorck, Casta{\~{n}}eda, Cherniadev,
  Da, Ding, Fan, Fang, Fox, Hu, et~al.]{bjorck2025gr00t}
{NVIDIA}, Johan Bjorck, Fernando Casta{\~{n}}eda, Nikita Cherniadev, Xingye Da,
  Runyu Ding, Linxi~``Jim'' Fan, Yu~Fang, Dieter Fox, Fengyuan Hu, et~al.
\newblock {GR00T N1: An Open Foundation Model for Generalist Humanoid Robots}.
\newblock \emph{arXiv preprint arXiv:2503.14734}, 2025.

\bibitem[{Octo Model Team} et~al.(2024){Octo Model Team}, Ghosh, Walke,
  Pertsch, Black, Mees, Dasari, Hejna, Kreiman, Xu, et~al.]{octo2024}
{Octo Model Team}, Dibya Ghosh, Homer Walke, Karl Pertsch, Kevin Black, Oier
  Mees, Sudeep Dasari, Joey Hejna, Tobias Kreiman, Charles Xu, et~al.
\newblock {Octo: An Open-Source Generalist Robot Policy}.
\newblock In \emph{Robotics: Science and Systems (RSS)}, 2024.

\bibitem[Park et~al.(2026{\natexlab{a}})Park, Kim, Han, and Yun]{park2026watch}
Jeongeun Park, Taekyung Kim, Dongyoon Han, and Sangdoo Yun.
\newblock {Learning Transferable World-Action Models from Task-Paired Human
  Videos}.
\newblock \emph{arXiv preprint arXiv:2610.14351}, 2026{\natexlab{a}}.

\bibitem[Park et~al.(2026{\natexlab{b}})Park, Jung, Kim, Jang, and
  Shin]{park2026h2rb}
Junhyeong Park, Wook Jung, Taeyoung Kim, Huiwon Jang, and Jinwoo Shin.
\newblock {Human-to-Robot Transfer via Bridging Representation and Action Space
  in VLAs}.
\newblock \emph{arXiv preprint arXiv:2611.04391}, 2026{\natexlab{b}}.

\bibitem[Pertsch et~al.(2025)Pertsch, Stachowicz, Ichter, Driess, Nair, Vuong,
  Mees, Finn, and Levine]{pertsch2025fast}
Karl Pertsch, Kyle Stachowicz, Brian Ichter, Danny Driess, Suraj Nair, Quan
  Vuong, Oier Mees, Chelsea Finn, and Sergey Levine.
\newblock {FAST: Efficient Action Tokenization for Vision-Language-Action
  Models}.
\newblock In \emph{Robotics: Science and Systems (RSS)}, 2025.

\bibitem[{Physical Intelligence} et~al.(2025){Physical Intelligence}, Black,
  Brown, Darpinian, Dhabalia, Driess, Esmail, Equi, Finn, Fusai,
  et~al.]{intelligence2025pi05}
{Physical Intelligence}, Kevin Black, Noah Brown, James Darpinian, Karan
  Dhabalia, Danny Driess, Adnan Esmail, Michael Equi, Chelsea Finn, Niccolo
  Fusai, et~al.
\newblock {$\pi_{0.5}$: a Vision-Language-Action Model with Open-World
  Generalization}.
\newblock In \emph{Conference on Robot Learning (CoRL)}, 2025.

\bibitem[Schmidt and Jiang(2024)]{schmidt2024lapo}
Dominik Schmidt and Minqi Jiang.
\newblock {Learning to Act without Actions}.
\newblock In \emph{International Conference on Learning Representations
  (ICLR)}, 2024.

\bibitem[Shi et~al.(2025)Shi, Ichter, Equi, Ke, Pertsch, Vuong, Tanner,
  Walling, Wang, Fusai, Li-Bell, Driess, Groom, Levine, and
  Finn]{shi2025hirobot}
Lucy~Xiaoyang Shi, Brian Ichter, Michael Equi, Liyiming Ke, Karl Pertsch, Quan
  Vuong, James Tanner, Anna Walling, Haohuan Wang, Niccolo Fusai, Adrian
  Li-Bell, Danny Driess, Lachy Groom, Sergey Levine, and Chelsea Finn.
\newblock {{Hi Robot}: Open-Ended Instruction Following with Hierarchical
  Vision-Language-Action Models}.
\newblock In \emph{International Conference on Machine Learning (ICML)}, 2025.

\bibitem[Sim{\'e}oni et~al.(2025)Sim{\'e}oni, Vo, Seitzer, Baldassarre, Oquab,
  Jose, Khalidov, Szafraniec, Yi, Ramamonjisoa, et~al.]{simeoni2025dinov3}
Oriane Sim{\'e}oni, Huy~V. Vo, Maximilian Seitzer, Federico Baldassarre, Maxime
  Oquab, Cijo Jose, Vasil Khalidov, Marc Szafraniec, Seungeun Yi, Micha{\"e}l
  Ramamonjisoa, et~al.
\newblock {DINOv3}.
\newblock \emph{arXiv preprint arXiv:2508.10104}, 2025.

\bibitem[{Team Wan} et~al.(2025){Team Wan}, Wang, Ai, Wen, Mao, Xie, Chen, Yu,
  Zhao, Yang, et~al.]{wan2025}
{Team Wan}, Ang Wang, Baole Ai, Bin Wen, Chaojie Mao, Chen-Wei Xie, Di~Chen,
  Feiwu Yu, Haiming Zhao, Jianxiao Yang, et~al.
\newblock {Wan: Open and Advanced Large-Scale Video Generative Models}.
\newblock \emph{arXiv preprint arXiv:2503.20314}, 2025.

\bibitem[Wang et~al.(2023)Wang, Fan, Sun, Zhang, Fei-Fei, Xu, Zhu, and
  Anandkumar]{wang2023mimicplay}
Chen Wang, Linxi Fan, Jiankai Sun, Ruohan Zhang, Li~Fei-Fei, Danfei Xu, Yuke
  Zhu, and Anima Anandkumar.
\newblock {MimicPlay: Long-Horizon Imitation Learning by Watching Human Play}.
\newblock In \emph{Conference on Robot Learning (CoRL)}, 2023.

\bibitem[Wang et~al.(2024)Wang, Chen, Zhao, and He]{wang2024hpt}
Lirui Wang, Xinlei Chen, Jialiang Zhao, and Kaiming He.
\newblock {Scaling Proprioceptive-Visual Learning with Heterogeneous
  Pre-trained Transformers}.
\newblock In \emph{Advances in Neural Information Processing Systems
  (NeurIPS)}, 2024.

\bibitem[Wang et~al.(2026)Wang, Zhang, Zhan, Zhao, Wang, and
  Bian]{wang2025colaworld}
Yucen Wang, Fengming Zhang, De-Chuan Zhan, Li~Zhao, Kaixin Wang, and Jiang
  Bian.
\newblock {Co-Evolving Latent Action World Models}.
\newblock In \emph{International Conference on Machine Learning (ICML)}, 2026.

\bibitem[Wen et~al.(2024)Wen, Lin, So, Chen, Dou, Gao, and Abbeel]{wen2024atm}
Chuan Wen, Xingyu Lin, John So, Kai Chen, Qi~Dou, Yang Gao, and Pieter Abbeel.
\newblock {Any-point Trajectory Modeling for Policy Learning}.
\newblock In \emph{Robotics: Science and Systems (RSS)}, 2024.

\bibitem[Wu et~al.(2024)Wu, Jing, Cheang, Chen, Xu, Li, Liu, Li, and
  Kong]{wu2024gr1}
Hongtao Wu, Ya~Jing, Chilam Cheang, Guangzeng Chen, Jiafeng Xu, Xinghang Li,
  Minghuan Liu, Hang Li, and Tao Kong.
\newblock {Unleashing Large-Scale Video Generative Pre-training for Visual
  Robot Manipulation}.
\newblock In \emph{International Conference on Learning Representations
  (ICLR)}, 2024.

\bibitem[Wu et~al.(2025)Wu, Liu, Xie, Wang, Li, Yang, Li, Zhu, Wu, Liu,
  et~al.]{wu2025robocoin}
Shihan Wu, Xuecheng Liu, Shaoxuan Xie, Pengwei Wang, Xinghang Li, Bowen Yang,
  Zhe Li, Kai Zhu, Hongyu Wu, Yiheng Liu, et~al.
\newblock {RoboCOIN: An Open-Sourced Bimanual Robotic Data Collection for
  Integrated Manipulation}.
\newblock \emph{arXiv preprint arXiv:2511.17441}, 2025.

\bibitem[Xiang et~al.(2026)Xiang, Liu, Li, Li, Li, Ding, and
  Deng]{xiang2026laptscale}
Zhiyuan Xiang, Peidong Liu, Mingyang Li, Jiawei Li, Wenhow Li, Wenbo Ding, and
  Xiang Deng.
\newblock {LAPT-Scale: Scaling Embodied Policies with Latent Action
  Pre-Training on Human Videos}.
\newblock In \emph{Conference on Robot Learning (CoRL)}, 2026.
\newblock arXiv:2610.13732.

\bibitem[{Xiaomi Robotics Team} et~al.(2026){Xiaomi Robotics Team}, Guo, Jin,
  Li, Li, Li, Liu, Peng, Qin, Su, et~al.]{xr1}
{Xiaomi Robotics Team}, Jun Guo, Piaopiao Jin, Jason Li, Peiyan Li, Yingyan Li,
  Futeng Liu, Wanli Peng, Optimus Qin, Yifei Su, et~al.
\newblock {Xiaomi-Robotics-1: Scaling Vision-Language-Action Models with over
  100K Hours of Real-World Trajectories}.
\newblock \emph{arXiv preprint arXiv:2607.15330}, 2026.

\bibitem[Xie et~al.(2026)Xie, Tian, Liu, Wang, Sun, and Ding]{xie2026geolam}
Yifan Xie, Hekun Tian, Jinkun Liu, YuAn Wang, Qiao Sun, and Wenbo Ding.
\newblock {{GeoLAM}: Learning {Geometry-Grounded} Latent Actions from Unlabeled
  Human Videos}.
\newblock \emph{arXiv preprint arXiv:2609.17099}, 2026.

\bibitem[Xu et~al.(2023)Xu, Xu, Chi, Veloso, and Song]{xu2023xskill}
Mengda Xu, Zhenjia Xu, Cheng Chi, Manuela Veloso, and Shuran Song.
\newblock {XSkill: Cross Embodiment Skill Discovery}.
\newblock In \emph{Conference on Robot Learning (CoRL)}, 2023.

\bibitem[Xu et~al.(2024)Xu, Xu, Xu, Chi, Wetzstein, Veloso, and
  Song]{xu2024im2flow2act}
Mengda Xu, Zhenjia Xu, Yinghao Xu, Cheng Chi, Gordon Wetzstein, Manuela Veloso,
  and Shuran Song.
\newblock {Flow as the Cross-Domain Manipulation Interface}.
\newblock In \emph{Conference on Robot Learning (CoRL)}, 2024.

\bibitem[Yang et~al.(2026)Yang, Dagli, Zook, Hadfield, Goyal, Birchfield,
  Ramos, and Tremblay]{robolab}
Jenai~Xuning Yang, Rishit Dagli, Alex Zook, Hugo Hadfield, Ankit Goyal, Stan
  Birchfield, Fabio Ramos, and Jonathan Tremblay.
\newblock {RoboLab: A High-Fidelity Simulation Benchmark for Analysis of Task
  Generalist Policies}.
\newblock In \emph{Robotics: Science and Systems (RSS)}, 2026.

\bibitem[Yang et~al.(2025)Yang, Yu, Wu, Yan, Li, Cheng, Zou, Fang, Cheng, Qiu,
  et~al.]{yang2025egovla}
Ruihan Yang, Qinxi Yu, Yecheng Wu, Rui Yan, Borui Li, An-Chieh Cheng, Xueyan
  Zou, Yunhao Fang, Xuxin Cheng, Ri-Zhao Qiu, et~al.
\newblock {EgoVLA: Learning Vision-Language-Action Models from Egocentric Human
  Videos}.
\newblock \emph{arXiv preprint arXiv:2507.12440}, 2025.

\bibitem[Yao et~al.(2026)Yao, Feng, Tong, Yun, Chau, and Liu]{yao2026unilap}
Lei Yao, Qiao Feng, Mutian Tong, Qihao Yun, Lap-Pui Chau, and Lingjie Liu.
\newblock {{UniLAP}: A Unified Latent Action Policy for {Cross-Embodiment}
  Manipulation}.
\newblock \emph{arXiv preprint arXiv:2610.16969}, 2026.

\bibitem[Ye et~al.(2025)Ye, Jang, Jeon, Joo, Yang, Peng, Mandlekar, Tan, Chao,
  Lin, et~al.]{ye2024lapa}
Seonghyeon Ye, Joel Jang, Byeongguk Jeon, Sejune Joo, Jianwei Yang, Baolin
  Peng, Ajay Mandlekar, Reuben Tan, Yu-Wei Chao, Bill~Yuchen Lin, et~al.
\newblock {Latent Action Pretraining from Videos}.
\newblock In \emph{International Conference on Learning Representations
  (ICLR)}, 2025.

\bibitem[Ye et~al.(2026)Ye, Ge, Zheng, Gao, Yu, et~al.]{ye2026dreamzero}
Seonghyeon Ye, Yunhao Ge, Kaiyuan Zheng, Shenyuan Gao, Sihyun Yu, et~al.
\newblock {World Action Models are Zero-shot Policies}.
\newblock \emph{arXiv preprint arXiv:2602.15922}, 2026.

\bibitem[Zhang et~al.(2024)Zhang, Xu, Liu, Yu, Li, Gao, Fei, Yin, Wu, Jiang,
  et~al.]{zhang2024vlabench}
Shiduo Zhang, Zhe Xu, Peiju Liu, Xiaopeng Yu, Yuan Li, Qinghui Gao, Zhaoye Fei,
  Zhangyue Yin, Zuxuan Wu, Yu-Gang Jiang, et~al.
\newblock {VLABench: A Large-Scale Benchmark for Language-Conditioned Robotics
  Manipulation with Long-Horizon Reasoning Tasks}.
\newblock \emph{arXiv preprint arXiv:2412.18194}, 2024.

\bibitem[Zhao et~al.(2026{\natexlab{a}})Zhao, Tang, Wang, Zhu, Huang, Zhao,
  Zhao, Li, Huang, Li, et~al.]{rynnworld2026}
Haoyu Zhao, Yinzhou Tang, Zixuan Wang, Minghao Zhu, Dongchi Huang, Xingyue
  Zhao, Qin Zhao, Kehan Li, Siteng Huang, Xin Li, et~al.
\newblock {RynnWorld-Latent: A Cross-Embodiment World Model Conditioned on
  Universal Latent Actions}.
\newblock \emph{arXiv preprint arXiv:2610.36791}, 2026{\natexlab{a}}.

\bibitem[Zhao et~al.(2026{\natexlab{b}})Zhao, Zhao, Su, Hou, Tang, Wang, Li,
  Jiang, Zeng, Chen, Zhao, Huang, Li, and Li]{zhao2026rynnvla}
Haoyu Zhao, Xingyue Zhao, Zhian Su, Bohan Hou, Yinzhou Tang, Fengyi Wang, Kehan
  Li, Yuming Jiang, Zhenyu Zeng, Mingxiu Chen, Deli Zhao, Siteng Huang, Xin Li,
  and Zhongyu Li.
\newblock {{RynnVLA-Latent}: Scaling Robotic Manipulation Foundation Models
  with {3D-Grounded} Latent Actions}.
\newblock \emph{arXiv preprint arXiv:2610.34356}, 2026{\natexlab{b}}.

\bibitem[Zheng et~al.(2025{\natexlab{a}})Zheng, Li, Liu, Zheng, Wang, Ou, Liu,
  Liu, Zhang, and Zhan]{zheng2025uniact}
Jinliang Zheng, Jianxiong Li, Dongxiu Liu, Yinan Zheng, Zhihao Wang, Zhonghong
  Ou, Yu~Liu, Jingjing Liu, Ya-Qin Zhang, and Xianyuan Zhan.
\newblock {Universal Actions for Enhanced Embodied Foundation Models}.
\newblock In \emph{IEEE/CVF Conference on Computer Vision and Pattern
  Recognition (CVPR)}, 2025{\natexlab{a}}.

\bibitem[Zheng et~al.(2025{\natexlab{b}})Zheng, Li, Wang, Liu, Kang, Feng,
  Zheng, Zou, Chen, Zeng, Zhang, Pang, Liu, Wang, and Zhan]{zheng2025xvla}
Jinliang Zheng, Jianxiong Li, Zhihao Wang, Dongxiu Liu, Xirui Kang, Yuchun
  Feng, Yinan Zheng, Jiayin Zou, Yilun Chen, Jia Zeng, Ya-Qin Zhang, Jiangmiao
  Pang, Jingjing Liu, Tai Wang, and Xianyuan Zhan.
\newblock {X-VLA: Soft-Prompted Transformer as Scalable Cross-Embodiment
  Vision-Language-Action Model}.
\newblock \emph{arXiv preprint arXiv:2510.10274}, 2025{\natexlab{b}}.

\bibitem[Zhou et~al.(2026)Zhou, Zhang, Xu, Fan, Zhao, Wang, Luo, Yang, Zhu,
  Shen, Liang, and Xu]{zerowam}
Jiaming Zhou, Qihang Zhang, Gangwei Xu, Cunxin Fan, Yujie Zhao, Ruilin Wang,
  Yiming Luo, Shuai Yang, Xing Zhu, Yujun Shen, Junwei Liang, and Yinghao Xu.
\newblock {Zero-WAM: In-Context World-Action Modeling from Human Videos for
  Open-Ended Task Generalization}.
\newblock \emph{arXiv preprint arXiv:2608.26103}, 2026.

\bibitem[Zhu et~al.(2025)Zhu, Yu, Feng, Burchfiel, Shah, and Gupta]{zhu2025uwm}
Chuning Zhu, Raymond Yu, Siyuan Feng, Benjamin Burchfiel, Paarth Shah, and
  Abhishek Gupta.
\newblock {Unified World Models: Coupling Video and Action Diffusion for
  Pretraining on Large Robotic Datasets}.
\newblock In \emph{Robotics: Science and Systems (RSS)}, 2025.

\end{thebibliography}
}

\clearpage
{%
  {\huge\sffamily Appendix\par}
  \vspace{.6em}
  {\small
   \hyperref[sec:supp_results]{Additional results}\enspace\textperiodcentered\enspace
   \hyperref[sec:supp_impl]{Implementation details}\enspace\textperiodcentered\enspace
   \hyperref[sec:supp_data]{Training data}\enspace\textperiodcentered\enspace
   \hyperref[sec:supp_eval]{Evaluation protocols}\par}
  \vspace{1.2em}
}
\appendix
\setcounter{table}{0}
\setcounter{figure}{0}
\renewcommand{\thetable}{S\arabic{table}}
\renewcommand{\thefigure}{S\arabic{figure}}
\renewcommand{\theHtable}{S\arabic{table}}
\renewcommand{\theHfigure}{S\arabic{figure}}
\suppressfloats[t]
\section{Additional results}
\label{sec:supp_results}

\subsection{Encoder and decoder ablations}
We ablate the encoder and decoder one at a time. For the encoder ablation, we replace the 8B VLM with a \spAblDinoEncSize{}-parameter encoder that takes frozen DINOv3 ViT-L/16 features~\citep{simeoni2025dinov3} as input. For the decoder ablation, we replace the 16B WAM with per-dataset MLPs (\spAblMlpBankSize{} parameters in total) that turn the latent and robot state into actions. We retrain the encoder and decoder together for \spAblTeacherSteps{} steps in each ablation. The baseline uses the original VLM encoder and WAM decoder at the same training step.

We use each encoder-decoder to train a latent VLA for \spAblStudentSteps{} steps from each of two initializations: Xiaomi-Robotics-1~\citep{xr1} and Qwen3-VL-4B. We evaluate every policy with its corresponding decoder on all \spAblTasks{} RoboLab tasks. Our VLM encoder performs similarly to or slightly better than the DINOv3 encoder across the two initializations. The WAM decoder substantially outperforms the per-dataset MLP action decoders with both initializations (\cref{tab:abl_policy}). This ablation shows that the WAM decoder is essential for training a high-performing latent VLA in our setup.
\begin{table}[htbp]
\centering
\caption{\textbf{Ablation study on encoder and decoder choice.} Each encoder-decoder trains for \spAblTeacherSteps{} steps and each latent VLA for \spAblStudentSteps{} steps. We evaluate on all \spAblTasks{} RoboLab tasks (\spAblEpisodes{} episodes per arm). $\Delta$ is the change relative to the original VLM encoder and WAM decoder with the same policy initialization.}
\label{tab:abl_policy}
\footnotesize
\begin{tabular}{@{}lrrrr@{}}
\toprule
 & \multicolumn{2}{c}{Xiaomi-Robotics-1} & \multicolumn{2}{c}{Qwen3-VL-4B} \\
\cmidrule(lr){2-3}\cmidrule(l){4-5}
Encoder-decoder & SR (\%) & $\Delta$ (pp) & SR (\%) & $\Delta$ (pp) \\
\midrule
\rowcolor{black!6}
Ours & \textbf{\spAblOursX} & -- & \textbf{\spAblOursQ} & -- \\
DINOv3 encoder & \spAblDinoX & \spAblDinoXD & \spAblDinoQ & \spAblDinoQD \\
MLP decoder (no WAM) & \spAblMlpX & \spAblMlpXD & \spAblMlpQ & \spAblMlpQD \\
\bottomrule
\end{tabular}
\end{table}

\subsection{Speeding up policy inference}
\label{sec:supp_latency}
We evaluate several ways to speed up inference. We train two \spSdParams{}-parameter decoders on DROID: a regression transformer and a ten-step flow transformer. With the latent policy fixed, they achieve \spSdTfFull\% and \spSdFlowFull\% success on RoboLab-120, compared with \pwNineteenThrSR\% for the one-step WAM. They take \spSdBenchTf{} and \spSdBenchFlow{} s per call, about half the WAM's \latStepOurs{} s. For the one-step WAM, we skip the encoder by reusing the policy's previous predicted latent. This variant achieves \spWamNoEncSR\% success on RoboLab-120 at \spWamNoEncTime{} s per call (\spWamNoEncAction{} ms per action; \cref{tab:smalldec}).

\begin{table}[!t]
\centering
\caption{\textbf{Decoder choice and inference latency.} Success is measured across all 120 RoboLab tasks. Calls return 32 actions for Cosmos3-Nano-Policy and 16 for our variants. For the encoder-free WAM and the two small transformers, we measure inference speed on one A100-80GB and average latency over \spSdBenchCalls{} calls.}
\label{tab:smalldec}
\label{tab:latency}
\footnotesize
\setlength{\tabcolsep}{5pt}
\begin{tabular}{@{}lrrr@{}}
\toprule
 & & \multicolumn{2}{c}{A100 latency} \\
\cmidrule(l){3-4}
Policy / decoder & RoboLab SR (\%) & s/call & ms/action \\
\midrule
Cosmos3-Nano-Policy~\citep{cosmos3} & \rlPubCosmosNanoSR & \latStepCosmosExact & \latActCosmos \\
\rowcolor{black!6}
One-step WAM & \textbf{\pwNineteenThrSR} & \latStepOurs & \latActOursMid \\
One-step WAM (no encoder) & \spWamNoEncSR & \spWamNoEncTime & \spWamNoEncAction \\
Small transformer & \spSdTfFull & \spSdBenchTf{} & \spSdBenchTfAction{} \\
Small flow transformer & \spSdFlowFull & \spSdBenchFlow{} & \spSdBenchFlowAction{} \\
\bottomrule
\end{tabular}
\end{table}

\subsection{Reconstruction with swapped latents}
We test whether the decoder uses the latent to recover motion by reconstructing windows offline from \spReconTrainSets{} training datasets and \spReconHeldSplits{} held-out splits. Every condition uses the same \spReconWindows{} windows per dataset or split (\spReconHumanWindows{} for Human2Robot). Holding the first frame and robot state fixed, we supply the correct latent, one from another window of the same episode, one from another episode, or none. The correct latent yields the lowest video and action errors, showing that the latent adds motion information beyond the initial observation. Reconstruction also improves over training (\cref{tab:ablation}).

\begin{table}[!t]
\centering
\footnotesize
\caption{\textbf{Offline reconstruction with swapped latents.} Video error is pixel MAE (0--255) over frames 1--16. Action error is the 3D gripper position error (mm), measured on the 10 datasets or splits with arm or wrist pose data. Each reported error is the median of the per-entry means. The bottom rows use the clip's own latent at four training checkpoints.}
\label{tab:ablation}
\begin{tabular}{@{}lrr@{}}
\toprule
Latent given & Video MAE & Action (mm) \\
\midrule
\multicolumn{3}{@{}l}{\emph{Step 200k}}\\
\quad Own latent & \rcAbsVidOwn & \rcAbsActOwn \\
\quad Same episode, other window & \rcAbsVidNear & \rcAbsActNear \\
\quad Other episode & \rcAbsVidFar & \rcAbsActFar \\
\quad No latent & \rcAbsVidNone & \rcAbsActNone \\
\midrule
\multicolumn{3}{@{}l}{\emph{Own latent, by training step}}\\
\quad 55.75k & \rcStepVidA & \rcStepActA \\
\quad 100k & \rcStepVidB & \rcStepActB \\
\quad 150k & \rcStepVidC & \rcStepActC \\
\quad 200k & \rcStepVidD & \rcStepActD \\
\bottomrule
\end{tabular}
\end{table}

\subsection{Policy pretraining}
\begin{table*}[tbp]
\centering
\caption{\textbf{Effect of multi-dataset policy training on RoboCasa365.} \emph{Mixture} uses multiple datasets; \emph{Benchmark only} uses the RoboCasa365 training split. Gain is the change in success rate (percentage points) from adding other datasets. The gain gap is the shared latent head's gain minus the per-embodiment heads' gain. Success rates, gains, and gain gaps are rounded separately from exact episode counts. Mixture scores are from Table~\ref{tab:xemb}.}
\label{tab:pretrain_rc}
\footnotesize
\begin{tabular}{@{}lrrrrrrr@{}}
\toprule
 & \multicolumn{3}{c}{Shared latent head} & \multicolumn{3}{c}{Per-embodiment heads} & \\
\cmidrule(lr){2-4}\cmidrule(lr){5-7}
Evaluation split & Mixture & Benchmark only & Gain & Mixture & Benchmark only & Gain & Gain gap \\
\midrule
\multicolumn{8}{@{}l}{\emph{RoboCasa365}} \\
Atomic, seen & \xembRoboCasaAtomicLatent & \spPtAtomicLRc & \spPtAtomicLGain & \xembRoboCasaAtomicPerhead & \spPtAtomicPRc & \spPtAtomicPGain & \spPtAtomicDid \\
Composite, seen & \xembRoboCasaCompSeenLatent & \spPtCompSeenLRc & \spPtCompSeenLGain & \xembRoboCasaCompSeenPerhead & \spPtCompSeenPRc & \spPtCompSeenPGain & \spPtCompSeenDid \\
\rowcolor{black!6}
Composite, unseen & \xembRoboCasaCompUnseenLatent & \spPtCompUnseenLRc & \textbf{\spPtCompUnseenLGain} & \xembRoboCasaCompUnseenPerhead & \spPtCompUnseenPRc & \spPtCompUnseenPGain & \spPtCompUnseenDid \\
\bottomrule
\end{tabular}
\end{table*}

\paragraph{Comparing output heads and backbones.}
We train three policies on DROID to compare latent-action prediction with direct action prediction. On RoboLab, the policies that predict robot actions directly with flow-matching and regression heads achieve \rlXembDroFlowSR\% and \rlXembDroPerheadSR\% success, respectively. The policy that predicts latent actions and decodes them with the WAM achieves \rlXembDroLatentSR\% (Table~\ref{tab:xemb}).
We then freeze the backbones trained with the latent and per-embodiment regression heads and fit fresh native-action heads on both. With fresh heads, the latent-trained backbone reaches \rhLatSR\%, while the regression-trained backbone matches its original policy at \rhPerSR\%. These results suggest that latent-action supervision improves the backbone, and that predicting latent actions and decoding them with the WAM outperforms direct action prediction.

\paragraph{How training on multiple datasets affects unseen tasks.}
To measure the benefit of data from other embodiments, we compare training on a mixture of datasets with training on RoboCasa365 alone. The mixture policies train for \xembSteps{} steps. We train the RoboCasa365-only policies for \spPtRcSteps{} steps to match the number of RoboCasa365 samples drawn during mixture training, about \spPtRcPasses{} passes' worth of samples. On unseen composite tasks, the mixture improves success by \spPtCompUnseenLGain{} points with the shared latent head and \spPtCompUnseenPGain{} points with per-embodiment heads (\cref{tab:pretrain_rc}). On unseen tasks, the shared latent head benefits more from adding data from other embodiments than per-embodiment heads do.

\subsection{Human-to-robot motion transfer}
We encode EgoDex~\citep{hoque2025egodex} human-hand video clips into latent actions and decode them into actions on four robots. We give UniSkill the same clips and start both methods from matched robot states. Our method outperforms UniSkill in matching source wrist direction and orientation on all four (\cref{tab:egodex}); across LIBERO, RoboCasa365, RoboLab, and RoboTwin, the median paired direction gain is \spEgdPoolDir{}.
\begin{table}[htbp]
\centering
\caption{\textbf{Human video to robot.} We decode \spEgdClips{} two-second EgoDex~\citep{hoque2025egodex} test clips on each robot, starting with the gripper open. We report medians of the Table~\ref{tab:transfer} motion metrics, with each window aligned using the head camera pose. Ours outperforms UniSkill~\citep{kim2025uniskill} on both metrics for all targets.}
\label{tab:egodex}
\footnotesize
\begin{tabular}{@{}lcccc@{}}
\toprule
 & \multicolumn{2}{c}{Direction} & \multicolumn{2}{c}{Orientation} \\
\cmidrule(lr){2-3}\cmidrule(l){4-5}
Target robot & UniSkill & Ours & UniSkill & Ours \\
\midrule
LIBERO & \spEgdLibDirUs & \textbf{\spEgdLibDirOurs} & \spEgdLibOriUs & \textbf{\spEgdLibOriOurs} \\
RoboCasa365 & \spEgdRcDirUs & \textbf{\spEgdRcDirOurs} & \spEgdRcOriUs & \textbf{\spEgdRcOriOurs} \\
RoboLab & \spEgdRlDirUs & \textbf{\spEgdRlDirOurs} & \spEgdRlOriUs & \textbf{\spEgdRlOriOurs} \\
RoboTwin & \spEgdRtwDirUs & \textbf{\spEgdRtwDirOurs} & \spEgdRtwOriUs & \textbf{\spEgdRtwOriOurs} \\
\bottomrule
\end{tabular}
\end{table}

\begin{figure}[htbp]
\centering
\includegraphics[width=0.62\linewidth]{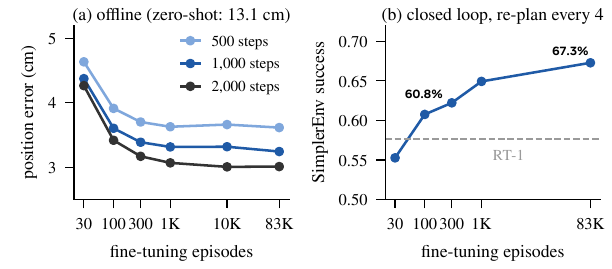}
\caption{\textbf{Effect of the decoder fine-tuning data budget.} (a) Mean position error on held-out RT-1 clips, by training set size and number of steps. (b) SimplerEnv success with the same latent policy, re-planning every \spSimExecShort{} actions, and a decoder fine-tuned for \spDecSweepSteps{} steps on each subset. The dashed line is reproduced RT-1.}
\label{fig:newrobot}
\end{figure}

\subsection{Adapting to new robots}
We adapt the decoder to two novel robot types: RT-1's Google Robot~\citep{brohan2023rt1} and the bimanual ARX-X5 in RoboTwin~2.0~\citep{chen2025robotwin}. For each robot, we fine-tune the decoder on its own training episodes.
\begin{figure*}[!t]
\centering
\includegraphics[width=\linewidth]{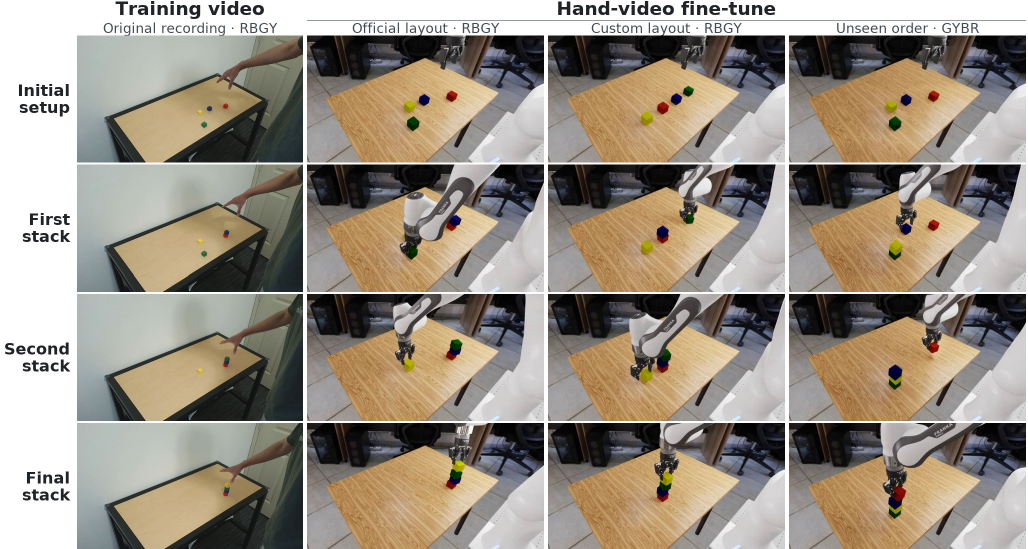}
\caption{\textbf{Ordered cube stacking after learning from hand videos.} Left: frames from the original RBGY training recording. Right: successful rollouts from the fine-tuned policy in \cref{tab:cube}, showing RBGY in the official and custom layouts and the unseen order GYBR. Letters list cube colors from bottom to top.}
\label{fig:supp_cube}
\end{figure*}

\paragraph{Offline reconstruction.}
The offline comparison measures reconstruction before and after decoder fine-tuning. We initialize the new action layers from Bridge's WidowX and RoboTwin's aloha-agilex, respectively. Fine-tuning lowers position and rotation errors on held-out clips for both robots (\cref{tab:newrobot}). On RT-1, \spRtSmallSteps{} steps with \spRtSmallEpisodes{} episodes cut position error from \spRtZsPos{} to \spRtSmallPos\,cm. On ARX-X5, training on clean scenes also improves reconstruction in randomized scenes. \Cref{fig:newrobot}a shows how RT-1 reconstruction changes with the number of fine-tuning episodes and steps.
\begin{table}[htbp]
\centering
\caption{\textbf{Decoder fine-tuning for new robots.} We reconstruct held-out clips with the encoder frozen and report mean motion cosine similarities and per-step errors. We score \spRtWindows{} RT-1 windows. For ARX-X5 we score arm windows with at least \spArxMoveMin\,cm of motion (\spArxCleanCount{} clean, \spArxRandCount{} randomized). Fine-tuning lowers position and rotation errors on both robots.}
\label{tab:newrobot}
\footnotesize
\setlength{\tabcolsep}{3pt}
\begin{tabular}{@{}lcccc@{}}
\toprule
Decoder & Direction & Orientation & Pos. (cm)$\downarrow$ & Rot. ($^\circ$)$\downarrow$ \\
\midrule
\multicolumn{5}{@{}l}{\emph{RT-1 (Google Robot)}}\\
Zero-shot & \spRtZsDir & \spRtZsOri & \spRtZsPos & \spRtZsRot \\
\spRtSmallSteps{} steps, \spRtSmallEpisodes{} episodes & \spRtSmallDir & \spRtSmallOri & \spRtSmallPos & \spRtSmallRot \\
\rowcolor{black!6}
\spNewFtSteps{} steps, all episodes & \textbf{\spRtFullDir} & \textbf{\spRtFullOri} & \textbf{\spRtFullPos} & \textbf{\spRtFullRot} \\
\midrule
\multicolumn{5}{@{}l}{\emph{RoboTwin~2.0 ARX-X5, clean scenes}}\\
Zero-shot & \spArxCleanZsDir & \spArxCleanZsOri & \spArxCleanZsPos & \spArxCleanZsRot \\
\rowcolor{black!6}
\spNewFtSteps{} steps & \textbf{\spArxCleanFtDir} & \textbf{\spArxCleanFtOri} & \textbf{\spArxCleanFtPos} & \textbf{\spArxCleanFtRot} \\
\midrule
\multicolumn{5}{@{}l}{\emph{RoboTwin~2.0 ARX-X5, randomized scenes}}\\
Zero-shot & \spArxRandZsDir & \spArxRandZsOri & \spArxRandZsPos & \spArxRandZsRot \\
\rowcolor{black!6}
\spNewFtSteps{} steps & \textbf{\spArxRandFtDir} & \textbf{\spArxRandFtOri} & \textbf{\spArxRandFtPos} & \textbf{\spArxRandFtRot} \\
\bottomrule
\end{tabular}
\end{table}

\begin{table}[!t]
\centering
\caption{\textbf{Closed-loop success in SimplerEnv~\citep{li2024simplerenv}.} Google Robot success (\%) with visual matching (VM) and variant aggregation (VA). Decoder fine-tuning: \spNewFtSteps{} steps, \spSimDecFullEpisodes{} RT-1 episodes.}
\label{tab:simpler}
\footnotesize
\setlength{\tabcolsep}{3pt}
\begin{tabular}{@{}llccc@{}}
\toprule
 & & & \multicolumn{2}{c}{RT-1} \\
\cmidrule(l){4-5}
Task & & Ours (\spSimExecShort{} actions) & reproduced & published \\
\midrule
Pick coke can & VM & \spSimCokeVmFour & \spSimCokeVmRt & \spSimCokeVmPub \\
 & VA & \spSimCokeVaFour & \spSimCokeVaRt & \spSimCokeVaPub \\
Move near & VM & \spSimNearVmFour & \spSimNearVmRt & \spSimNearVmPub \\
 & VA & \spSimNearVaFour & \spSimNearVaRt & \spSimNearVaPub \\
Open/close drawer & VM & \spSimDrawerVmFour & \spSimDrawerVmRt & \spSimDrawerVmPub \\
 & VA & \spSimDrawerVaFour & \spSimDrawerVaRt & \spSimDrawerVaPub \\
Apple into drawer & VM & \spSimAppleVmFour & \spSimAppleVmRt & \spSimAppleVmPub \\
 & VA & \spSimAppleVaFour & \spSimAppleVaRt & \spSimAppleVaPub \\
\midrule
\rowcolor{black!6}
All \spSimEpisodes{} episodes & & \textbf{\spSimAllFour} & \spSimAllRt & -- \\
\bottomrule
\end{tabular}
\end{table}

\paragraph{Closed-loop evaluation.}
In SimplerEnv, we evaluate our latent VLA on the Google Robot. We train it to predict the latent actions that the frozen encoder extracts from RT-1 demonstrations. We pair its \spSimPolicySteps{}-step checkpoint with the fine-tuned decoder. Replanning every \spSimExecShort{} actions gives \spSimAllFour\% success versus \spSimAllRt\% for our reproduction of the original RT-1 policy on the same episodes (\cref{tab:simpler}). With our latent VLA fixed, fine-tuning the decoder for \spDecSweepSteps{} steps on just \spSimDecHundredEpisodes{} RT-1 episodes gives \spSimDecHundredSR\% success (\cref{fig:newrobot}b). This shows that our decoder can adapt to a new embodiment with few training episodes.

\begin{figure*}[!t]
\centering
\includegraphics[width=\textwidth]{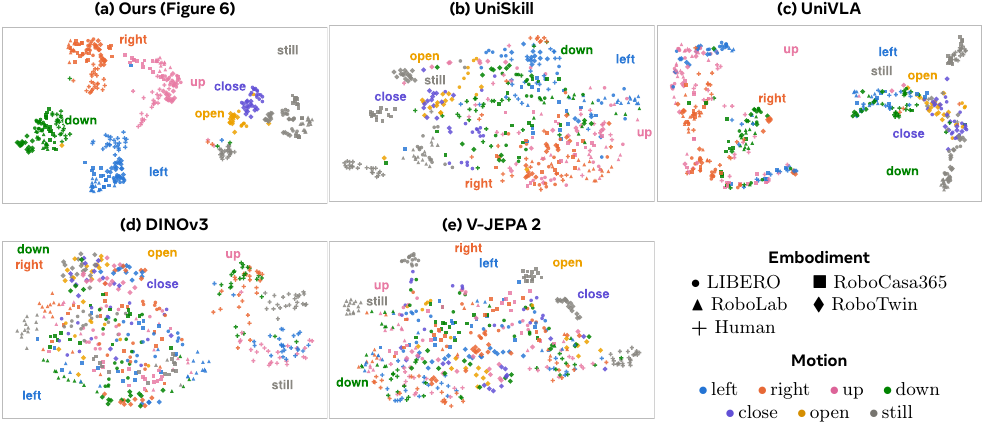}
\caption{\textbf{Latent maps of the same motion windows from different encoders.} Each panel shows an independent UMAP fit of the same \spUmapWindows{} windows from Figure~\ref{fig:latentmap}. Our latents cluster more clearly by motion, while the baseline maps show more overlap between motions. \Cref{tab:umap_neighbors} reports motion agreement in feature space.}
\label{fig:supp_umap_baselines}
\end{figure*}

\subsection{Learning from human videos}
\begin{table}[htbp]
\centering
\caption{\textbf{Fine-tuning a latent policy with human videos.} The official layout uses RoboLab's benchmark starting positions; the custom layout uses a new arrangement of the cubes. Letters list cube colors from bottom to top.}
\label{tab:cube}
\footnotesize
\begin{tabular*}{0.6\linewidth}{@{}l@{\extracolsep{\fill}}lrr@{}}
\toprule
Layout & Order & Before FT & After FT \\
\midrule
Official & RBGY & \spCubeStdRbgyOfficialBefore/\spCubeMainEpisodes & \spCubeStdRbgyOfficialAfter/\spCubeMainEpisodes \\
 & BRYG (seen) & \spCubeStdBrygOfficialBefore/\spCubeMainEpisodes & \spCubeStdBrygOfficialAfter/\spCubeMainEpisodes \\
 & BYRG (seen) & \spCubeStdByrgOfficialBefore/\spCubeMainEpisodes & \spCubeStdByrgOfficialAfter/\spCubeMainEpisodes \\
 & GYBR (held out) & \spCubeStdGybrBefore/\spCubeMainEpisodes & \spCubeStdGybrAfter/\spCubeMainEpisodes \\
 & GRYB (held out) & \spCubeStdGrybBefore/\spCubeMainEpisodes & \spCubeStdGrybAfter/\spCubeMainEpisodes \\
\midrule
Custom & RBGY & \spCubeStdRbgyCustomBefore/\spCubeMainEpisodes & \spCubeStdRbgyCustomAfter/\spCubeMainEpisodes \\
 & BRYG (seen) & \spCubeStdBrygCustomBefore/\spCubeMainEpisodes & \spCubeStdBrygCustomAfter/\spCubeMainEpisodes \\
 & BYRG (seen) & \spCubeStdByrgCustomBefore/\spCubeMainEpisodes & \spCubeStdByrgCustomAfter/\spCubeMainEpisodes \\
\bottomrule
\end{tabular*}
\end{table}

We test whether human videos can improve our latent policy on a RoboLab task it often fails: ``Stack the blocks in the order from bottom to top: red, blue, green, yellow'' (RBGY). We record \spCubeStdVideos{} videos of a person stacking cubes in all \spCubeOrders{} possible orders, using fixed and varied starting layouts. We reserve \spCubeHeldOrders{} orders for testing and exclude examples of those orders from training. A frozen encoder converts the training videos into latent actions. We fine-tune the Table~\ref{tab:robolab} policy for \spCubeFtSteps{} steps using the human demonstrations alongside DROID data.
We evaluate the policy before and after fine-tuning using RoboLab's standard instructions. On the benchmark order (RBGY), success rises from \spCubeStdRbgyOfficialBefore/\spCubeMainEpisodes{} to \spCubeStdRbgyOfficialAfter/\spCubeMainEpisodes{} in the official layout and from \spCubeStdRbgyCustomBefore/\spCubeMainEpisodes{} to \spCubeStdRbgyCustomAfter/\spCubeMainEpisodes{} in a custom layout. Both orders seen during training improve in both layouts. In the official layout, success on the two selected held-out orders rises from \spCubeStdGybrBefore/\spCubeMainEpisodes{} to \spCubeStdGybrAfter/\spCubeMainEpisodes{} for GYBR and from \spCubeStdGrybBefore/\spCubeMainEpisodes{} to \spCubeStdGrybAfter/\spCubeMainEpisodes{} for GRYB (\cref{tab:cube}). \Cref{fig:supp_cube} shows rollouts.

\subsection{Latent action maps across representations}
\begin{table}[htbp]
\centering
\caption{\textbf{Motion-label agreement among nearest neighbors (\%).} For each window, we find its five nearest neighbors by cosine similarity in feature space and check whether each has the same motion label. We report the percentage of matches across all windows. \emph{Across groups}: neighbors from a different dataset. \emph{Within group}: neighbors from the same dataset but a different episode. A random window from a different dataset has the same motion label \spUmapChancePct\% of the time.}
\label{tab:umap_neighbors}
\footnotesize
\begin{tabular*}{0.6\linewidth}{@{}l@{\extracolsep{\fill}}rrrr@{}}
\toprule
 & \multicolumn{2}{c}{Across groups} & \multicolumn{2}{c}{Within group} \\
\cmidrule(lr){2-3}\cmidrule(l){4-5}
Representation & Uncentered & Centered & Uncentered & Centered \\
\midrule
DINOv3 & 18.8 & 17.5 & 45.9 & 52.1 \\
V-JEPA 2 & 31.7 & 42.9 & 52.5 & 52.5 \\
UniVLA & 49.5 & 51.7 & 70.1 & 70.0 \\
UniSkill & 40.5 & 48.8 & 62.1 & 63.2 \\
Ours & \textbf{86.2} & \textbf{88.1} & \textbf{94.8} & \textbf{94.3} \\
\bottomrule
\end{tabular*}
\end{table}

\begin{table*}[!t]
\centering
\footnotesize
\setlength{\tabcolsep}{3pt}
\caption{\textbf{Training datasets.} The 19 robot and human datasets used in this work. Cams: camera count and core-camera resolution. Hz: control or video frame rate. Episodes and clips report dataset scale (17-frame windows).}
\label{tab:datasets}
\begin{tabular}{@{}llllllrr@{}}
\toprule
Dataset & Embodiment & Sim/real & Cams & Core $H{\times}W$ & Hz & Episodes & Clips \\
\midrule
DROID & Single-arm (Franka) & real & 3 & 288$\times$512 & 15 & \dsEpsDroid & \dsClipsDroid \\
RoboCasa365 & Single-arm (mobile) & sim & 3 & 256$\times$256 & 20 & \dsEpsRc & \dsClipsRc \\
EgoDex & Human hands & real & 1 & 288$\times$512 & 30 & \dsEpsEgo & \dsClipsEgo \\
HumanGen (human)~\citep{zerowam} & Human & gen. & 1 & 288$\times$384 & 24 & \dsEpsHg & \dsClipsHg \\
RoboDojo-sim & Dual-arm & sim & 3 & 288$\times$384 & 25 & \dsEpsDojoSim & \dsClipsDojoSim \\
RoboDojo-real & Dual-arm (3 setups) & real & 3 & 288$\times$384 & 25, 30 & \dsEpsDojoReal & \dsClipsDojoReal \\
Human2Robot & Human or single-arm & real & 2 & 224$\times$400 & 15 & \dsEpsHtr & \dsClipsHtr \\
RoboTwin 2.0 (clean) & Dual-arm & sim & 3 & 288$\times$384 & 30 & \dsEpsRtw & \dsClipsRtw \\
LIBERO (5 suites) & Single-arm (Franka) & sim & 2 & 256$\times$256 & 20 & \dsEpsLibero & \dsClipsLibero \\
InternData-A1 & Single- and dual-arm & sim & 2--3 & 288$\times$384 & 30 & \dsEpsIntern & \dsClipsIntern \\
RoboCOIN & Dual-arm & real & 3 & 288$\times$(384, 512) & 10 & \dsEpsCoin & \dsClipsCoin \\
AgiBot World & Dual-arm (waist/head) & real & 3 & 288$\times$384 & 10 & \dsEpsAgiBot & \dsClipsAgiBot \\
RoboTwin-HG (robot) & Dual-arm & sim & 3 & 288$\times$384 & 50, 25 & \dsEpsRtwHg & \dsClipsRtwHg \\
RoboMIND AgileX & Dual-arm & real & 3 & 288$\times$384 & 30 & \dsEpsRmAgilex & \dsClipsRmAgilex \\
RoboMIND TienKung & Humanoid & real & 1 & 288$\times$384 & 30 & \dsEpsRmTienkung & \dsClipsRmTienkung \\
RoboMIND UR & Single-arm (UR) & real & 1 & 288$\times$384 & 30 & \dsEpsRmUr & \dsClipsRmUr \\
RoboMIND Franka 3-cam & Single-arm (Franka) & real & 3 & 288$\times$512 & 30 & \dsEpsRmFrankaThree & \dsClipsRmFrankaThree \\
RoboMIND Franka 1-cam & Single-arm (Franka) & real & 1 & 288$\times$512 & 30 & \dsEpsRmFrankaOne & \dsClipsRmFrankaOne \\
Bridge (OXE) & Single-arm (WidowX) & real & 1 & 288$\times$384 & 5 & \dsEpsBridge & \dsClipsBridge \\
\bottomrule
\end{tabular}
\end{table*}

To compare how representations group motion across embodiments, we reuse all \spUmapWindows{} windows from Figure~\ref{fig:latentmap}. UniSkill~\citep{kim2025uniskill} and UniVLA~\citep{bu2025univla} encode the first and last frames as a skill embedding and a quantized latent action, respectively. For DINOv3~\citep{simeoni2025dinov3}, we encode the first and last RGB frames and subtract their spatially averaged patch features (last minus first). For V-JEPA~2~\citep{assran2025vjepa2}, we pool patches at each time step of a 16-frame clip and concatenate the temporal features.

We subtract each benchmark or human-video group's mean feature vector to reduce group-level offsets, then $\ell_2$-normalize each window. We fit UMAP~\citep{mcinnes2018umap} separately for each method (cosine, 30 neighbors, minimum distance 0.35; \cref{fig:supp_umap_baselines}). On the same 503 windows without mean subtraction, our encoder still outperforms the strongest baseline, UniVLA, in cross-group 5-nearest-neighbor motion agreement (86.2\% vs. 49.5\%, compared with 88.1\% vs. 51.7\% after centering).

\clearpage
\section{Implementation details}
\label{sec:supp_impl}
\subsection{Encoder-decoder}
The Qwen3-VL-8B encoder~\citep{qwen3vl} reads frames $\{0,4,8,12,16\}$ with spatiotemporal rotary positions. One query produces a $d{=}4096$ latent. The Cosmos3-Nano decoder~\citep{cosmos3} reconstructs video and actions from the latent, first frame and robot state. Its Qwen3-VL-8B understanding tower conditions generation in Wan2.2~\citep{wan2025} latents ($4\times$ temporal and $16\times$ spatial compression).

The action layout uses \implSharedDim{} of \implMaxActionDim{} channels for absolute end-effector pose, gripper and relative motion, with native channels after them. Arms are ordered left then right; single-arm robots use the right slot. We normalize by block, pad with zeros and mask missing channels.

We train both models with rank-\implLoraRank{} attention LoRA and equal video and action weights ($\lambda_v{=}\lambda_a{=}\implLossVideo$). Action layers, adapters, timestep embedding, encoder query and readout norm are trained in full. Training uses \trainSteps{} steps, \nGPUs{} GPUs and \clipsPerStep{} clips per step on the datasets in \cref{tab:datasets}. We use AdamW with a peak learning rate of $\implLR$, reached after \implWarmup{} warm-up steps and followed by linear decay. We evaluate the decoder with EMA weights.
\subsection{Latent VLA}
The latent policy starts from Xiaomi-Robotics-1~\citep{xr1}, using its Qwen3-VL-4B backbone with a latent-action head. The frozen encoder encodes DROID clips into latent actions. The policy learns to predict the next latent from the instruction, the previous latent, and frames $t{-}6,t{-}4,t{-}2,t$ from three cameras. We train this policy with \spDroidPolicyBatch{} windows per batch. In closed loop, the decoder turns each predicted latent into an action chunk using the robot's live frame and state.

For the multi-dataset comparison (Section~\ref{sec:exp_pretrain}), both policies start from vanilla Qwen3-VL-4B and train on identical windows from \xembDatasets{} robot datasets, with \xembGlobalBatch{} windows per batch. In both the DROID and multi-dataset settings, the peak base learning rate is \xembLrPeak{}; the heads use \spVlaHeadLrMult{} times the base rate.
\section{Training data}
\label{sec:supp_data}
\Cref{tab:datasets} lists the datasets used to train the encoder-decoder, reporting each dataset's embodiment, domain, camera setup, frame rate, and episode and clip counts.
\section{Evaluation protocols}
\label{sec:supp_eval}
\subsection{Robot benchmarks}
\paragraph{RoboLab-120.} We follow the official benchmark~\citep{robolab} with default instructions, reporting success and mean task progress.
\paragraph{RoboCasa365.} We use the official simulator and success criteria~\citep{robocasa365}, with separate atomic, seen composite, and unseen composite splits (Table~\ref{tab:xemb}).
\paragraph{RoboTwin.} We use the official RoboTwin~2.0 tasks and success criteria~\citep{chen2025robotwin}. The held-out evaluation split contains seven tasks: \texttt{move\_stapler\_pad}, \texttt{open\_microwave}, \texttt{place\_bread\_basket}, \texttt{place\_empty\_cup}, \texttt{place\_object\_scale}, \texttt{stack\_blocks\_three}, and \texttt{stamp\_seal}.
\paragraph{LIBERO.} We use the official simulator, start states and success criteria~\citep{liu2023libero} for the suites in Table~\ref{tab:xemb}.
\paragraph{SimplerEnv.} We follow the official Google Robot evaluation~\citep{li2024simplerenv} for visual matching and variant aggregation (\cref{tab:simpler}).

\subsection{LARY representation probe}
We use LARY's splits and frozen-feature MLP probe~\citep{nie2026lary}, reporting normalized validation MSE. We regress changes in end-effector pose and gripper state between the first and last frames (Table~\ref{tab:lary}).

\begin{table}[!t]
\centering
\caption{\textbf{Video-to-action transfer by source and target.} We expand Table~\ref{tab:transfer} into the 12 ordered pairs among LIBERO, RoboCasa365, RoboLab and RoboTwin, and the RT-1 and CALVIN transfers to LIBERO, RoboCasa365 and RoboLab. The pooled rows reproduce Table~\ref{tab:transfer}. Values are medians of direction and orientation cosine similarity over runs. Our method outperforms UniSkill on both metrics for every pair.}
\label{tab:transfer_full}
\footnotesize
\begin{tabular*}{0.6\linewidth}{@{}l@{\extracolsep{\fill}}cccc@{}}%
\toprule
 & \multicolumn{2}{c}{Direction} & \multicolumn{2}{c}{Orientation} \\
\cmidrule(lr){2-3}\cmidrule(lr){4-5}
 & UniSkill & Ours & UniSkill & Ours \\
\midrule
\multicolumn{5}{@{}l}{\emph{Same embodiment, demos from the training dataset}}\\
\quad LIBERO (full demos) & \mtOwnDirUs & \textbf{\mtOwnDirOurs} & \mtOwnOriUs & \textbf{\mtOwnOriOurs} \\
\multicolumn{5}{@{}l}{\emph{Same embodiment}}\\
\quad RoboLab & \tqRlDirUs & \textbf{\tqRlDirOurs} & \tqRlOriUs & \textbf{\tqRlOriOurs} \\
\quad RoboCasa & \tqRcDirUs & \textbf{\tqRcDirOurs} & \tqRcOriUs & \textbf{\tqRcOriOurs} \\
\quad RoboTwin & \tqRtwDirUs & \textbf{\tqRtwDirOurs} & \tqRtwOriUs & \textbf{\tqRtwOriOurs} \\
\quad LIBERO & \tqLibDirUs & \textbf{\tqLibDirOurs} & \tqLibOriUs & \textbf{\tqLibOriOurs} \\
\multicolumn{5}{@{}l}{\emph{Same embodiment, rotated camera view}}\\
\quad 30$^\circ$ & \tqCamThirtyDirUs & \textbf{\tqCamThirtyDirOurs} & \tqCamThirtyOriUs & \textbf{\tqCamThirtyOriOurs} \\
\quad 60$^\circ$ & \tqCamSixtyDirUs & \textbf{\tqCamSixtyDirOurs} & \tqCamSixtyOriUs & \textbf{\tqCamSixtyOriOurs} \\
\midrule
\multicolumn{5}{@{}l}{\emph{Different embodiment, seen robots}}\\
\quad LIBERO $\to$ RoboTwin & \tfLibRtwDirUs & \textbf{\tfLibRtwDirOurs} & \tfLibRtwOriUs & \textbf{\tfLibRtwOriOurs} \\
\quad LIBERO $\to$ RoboLab & \tfLibRlDirUs & \textbf{\tfLibRlDirOurs} & \tfLibRlOriUs & \textbf{\tfLibRlOriOurs} \\
\quad LIBERO $\to$ RoboCasa & \tfLibRcDirUs & \textbf{\tfLibRcDirOurs} & \tfLibRcOriUs & \textbf{\tfLibRcOriOurs} \\
\quad RoboTwin $\to$ LIBERO & \tfRtwLibDirUs & \textbf{\tfRtwLibDirOurs} & \tfRtwLibOriUs & \textbf{\tfRtwLibOriOurs} \\
\quad RoboTwin $\to$ RoboLab & \tfRtwRlDirUs & \textbf{\tfRtwRlDirOurs} & \tfRtwRlOriUs & \textbf{\tfRtwRlOriOurs} \\
\quad RoboTwin $\to$ RoboCasa & \tfRtwRcDirUs & \textbf{\tfRtwRcDirOurs} & \tfRtwRcOriUs & \textbf{\tfRtwRcOriOurs} \\
\quad RoboLab $\to$ LIBERO & \tfRlLibDirUs & \textbf{\tfRlLibDirOurs} & \tfRlLibOriUs & \textbf{\tfRlLibOriOurs} \\
\quad RoboLab $\to$ RoboTwin & \tfRlRtwDirUs & \textbf{\tfRlRtwDirOurs} & \tfRlRtwOriUs & \textbf{\tfRlRtwOriOurs} \\
\quad RoboLab $\to$ RoboCasa & \tfRlRcDirUs & \textbf{\tfRlRcDirOurs} & \tfRlRcOriUs & \textbf{\tfRlRcOriOurs} \\
\quad RoboCasa $\to$ LIBERO & \tfRcLibDirUs & \textbf{\tfRcLibDirOurs} & \tfRcLibOriUs & \textbf{\tfRcLibOriOurs} \\
\quad RoboCasa $\to$ RoboTwin & \tfRcRtwDirUs & \textbf{\tfRcRtwDirOurs} & \tfRcRtwOriUs & \textbf{\tfRcRtwOriOurs} \\
\quad RoboCasa $\to$ RoboLab & \tfRcRlDirUs & \textbf{\tfRcRlDirOurs} & \tfRcRlOriUs & \textbf{\tfRcRlOriOurs} \\
\quad \emph{pooled (Table~\ref{tab:transfer})} & \tqRtrDirUs & \textbf{\tqRtrDirOurs} & \tqRtrOriUs & \textbf{\tqRtrOriOurs} \\
\multicolumn{5}{@{}l}{\emph{Different embodiment, unseen source dataset}}\\
\quad RT-1 $\to$ LIBERO & \tfRtLibDirUs & \textbf{\tfRtLibDirOurs} & \tfRtLibOriUs & \textbf{\tfRtLibOriOurs} \\
\quad RT-1 $\to$ RoboCasa & \tfRtRcDirUs & \textbf{\tfRtRcDirOurs} & \tfRtRcOriUs & \textbf{\tfRtRcOriOurs} \\
\quad RT-1 $\to$ RoboLab & \tfRtRlDirUs & \textbf{\tfRtRlDirOurs} & \tfRtRlOriUs & \textbf{\tfRtRlOriOurs} \\
\quad \emph{RT-1, pooled (Table~\ref{tab:transfer})} & \nsRtUsDir & \textbf{\nsRtOursDir} & \nsRtUsOri & \textbf{\nsRtOursOri} \\
\quad CALVIN $\to$ LIBERO & \tfCalLibDirUs & \textbf{\tfCalLibDirOurs} & \tfCalLibOriUs & \textbf{\tfCalLibOriOurs} \\
\quad CALVIN $\to$ RoboCasa & \tfCalRcDirUs & \textbf{\tfCalRcDirOurs} & \tfCalRcOriUs & \textbf{\tfCalRcOriOurs} \\
\quad CALVIN $\to$ RoboLab & \tfCalRlDirUs & \textbf{\tfCalRlDirOurs} & \tfCalRlOriUs & \textbf{\tfCalRlOriOurs} \\
\quad \emph{CALVIN, pooled (Table~\ref{tab:transfer})} & \nsCalUsDir & \textbf{\nsCalOursDirTab} & \nsCalUsOri & \textbf{\nsCalOursOri} \\
\bottomrule
\end{tabular*}
\end{table}

\subsection{Video-to-action transfer}
\paragraph{Clips and execution.} We compare our method with UniSkill~\citep{kim2025uniskill} (Table~\ref{tab:transfer}). For same-robot transfer in LIBERO, \cref{tab:transfer_full} separates full demonstrations from short clips. The \emph{LIBERO (full demos)} row transfers \spTransferLibDemos{} complete training demonstrations from \spTransferLibDemoTasks{} tasks, with \spTransferLibDemoSeeds{} rollout seeds per demonstration. The \emph{LIBERO} row instead transfers \spTransferLibClips{} two-second clips from \spTransferLibClipTasks{} tasks used to train UniSkill. For cross-robot transfer we sample 100 two-second clips per source, using LIBERO validation episodes and one clip per held-out episode for RoboTwin, RoboCasa365 and RoboLab. For cross-robot transfer, we use each of LIBERO, RoboCasa365, RoboLab and RoboTwin as a source and decode its clips on each of the other three. RT-1 and CALVIN clips are transferred to LIBERO, RoboCasa365 and RoboLab. Both methods start the target robot from the same state. For each window of the source video, the method uses the encoded motion, the target robot's current camera image, and its current state to generate actions. The robot executes the decoded actions for that window. We then advance to the next source window and repeat with the robot's updated image and state.

\paragraph{Metrics and alignment.} For each window, we compare the source and executed end-effector displacements (direction) and wrist-rotation axes (orientation) by cosine similarity. We weight windows by the amount of source motion and report medians across runs. Orientation uses windows with a source turn of at least 5$^\circ$. For CALVIN, we use the relative 3D rotation between the cameras to compare source and target motion in the same coordinate frame. For the camera-view test, we yaw the LIBERO source camera by 30$^\circ$ or 60$^\circ$ around the mean gripper position and decode on LIBERO from its standard view.

For gripper agreement in Table~\ref{tab:transfer}, we label each window as opening, closing or unchanged. We report the fraction of scored windows in which the robot matches the source label, allowing a one-window offset. On RoboTwin we measure the motion of the arm moved by the source and score gripper agreement on the right arm.

\section{Future directions}
We hypothesize that encoding longer clips with fewer latent tokens encourages the model to capture higher-level motion patterns, while encoding shorter clips with more tokens preserves finer details of robot actions. To test this hypothesis, we will vary clip duration and latent token count independently and measure their effects on motion abstraction and action fidelity. For each setting, we will train a downstream latent policy with the same training budget and compare closed-loop task success at matched checkpoints to see how quickly each policy learns and how well it ultimately performs.

\paragraph{Code availability.} We will release the code for our method.

\clearpage

\end{document}